\pdfoutput=1
\documentclass[10pt,twocolumn,letterpaper]{article}

\usepackage[pagenumbers]{cvpr}

\usepackage{cuted}

\usepackage{currfile}

\usepackage{caption}
\makeatletter
\renewcommand\paragraph{\@startsection{paragraph}{4}{\z@}{10pt \@plus 2pt \@minus 2pt}{-1em}{\normalfont\normalsize\bfseries}}
\makeatother

\usepackage{xspace}
\newcommand{\miha}{ThinkMorph-MiHa\xspace}%

\usepackage{multirow}
\usepackage{tikz}
\usetikzlibrary{positioning,arrows.meta,calc}
\definecolor{txtF}{HTML}{FBE6D4}
\definecolor{callF}{HTML}{D5EEE5}
\definecolor{edF}{HTML}{E6DFF6}
\definecolor{ansF}{HTML}{DBE7F3}
\definecolor{modF}{HTML}{EFEFEC}

\usepackage{pifont}
\usetikzlibrary{shapes.symbols}
\definecolor{handc}{HTML}{1F9D78}
\definecolor{mindc}{HTML}{7B55C7}
\definecolor{badc}{RGB}{190,50,50}
\definecolor{goodc}{RGB}{40,140,60}
\definecolor{ansc}{HTML}{2F6FB0}
\definecolor{txtc}{HTML}{D9772B}
\definecolor{txtT}{HTML}{5C3412}
\definecolor{canvasc}{HTML}{F1F1EE}
\definecolor{mhskin}{HTML}{F2C6A0}
\definecolor{mhhair}{HTML}{3A3F47}
\definecolor{mhshirt}{HTML}{55657A}
\definecolor{mhmetal}{HTML}{6B7682}
\definecolor{mhdark}{HTML}{2B3540}
\definecolor{mhwood}{HTML}{EBD3AE}
\tikzset{
 mind/.pic={
  \node[cloud, cloud puffs=10, aspect=1.5, draw=mindc, fill=mindc!18, line width=0.8pt, minimum width=0.95cm, minimum height=0.62cm] {};
  \fill[mindc!60] (-0.36,-0.33) circle (0.055);
  \fill[mindc!60] (-0.47,-0.42) circle (0.03);
 },
 hand/.pic={
  \begin{scope}[rotate=35, line width=0.5pt]
   \fill[handc] (-0.42,-0.09) rectangle (0.22,0.09);
   \fill[handc!45!black] (-0.48,-0.09) rectangle (-0.42,0.09);
   \fill[handc!35] (0.22,-0.09) -- (0.42,0) -- (0.22,0.09) -- cycle;
   \fill[black!80] (0.36,-0.027) -- (0.42,0) -- (0.36,0.027) -- cycle;
  \end{scope}
 }
}
\usepackage{listings}
\lstdefinestyle{casestudy}{basicstyle=\ttfamily\scriptsize,breaklines=true,breakatwhitespace=false,columns=fullflexible,keepspaces=true,frame=single,framesep=2pt,rulecolor=\color{black!30},aboveskip=2pt,belowskip=4pt,showstringspaces=false,upquote=true}

\AtBeginDocument{%
  \Crefname{section}{Sec.}{Secs.}%
  \Crefname{figure}{Fig.}{Figs.}%
  \Crefname{table}{Tab.}{Tabs.}%
  \Crefname{equation}{Eq.}{Eqs.}%
}

\definecolor{cvprblue}{rgb}{0.21,0.49,0.74}
\usepackage[pagebackref,breaklinks,colorlinks,allcolors=cvprblue]{hyperref}
\usepackage{soul}

\title{Mind and Hand: Unifying Visual Imagination and Tool Use for Visual Reasoning}

\author{
Xinkun Wang$^{1*}$ \quad Linjie Li$^{2*}$ \quad Jiawei Gu$^{2*}$ \quad Ranjay Krishna$^{2\dagger}$\\
$^1$Carnegie Mellon University \quad $^2$University of Washington\\
\href{https://thinkmorph.github.io/miha/}{\textcolor{magenta}{thinkmorph.github.io/miha}}\\[-28pt]
}

\begin{document}
\maketitle
\begin{strip}
\centering
\includegraphics[width=\linewidth]{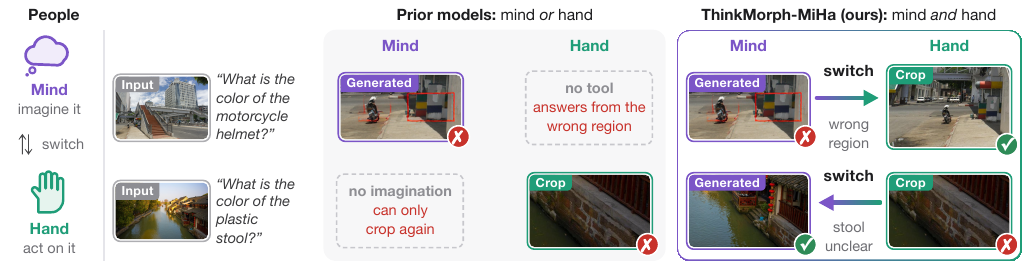}
\captionsetup{hypcap=false}
\captionof{figure}{Mind and hand. People solve visual problems by imagining (mind) and by acting (hand), and move between the two. Prior models have only one, and on two VStar questions each route fails once: imagination boxes the wrong region, and a crop leaves the object unclear. With one route, a model has nothing to turn to. \miha has both, and switches to the other route when one fails. All images are samples of our models; the prior-model panels reuse their failed steps for illustration.}
\captionsetup{hypcap=true}
\label{fig:teaser}%
\end{strip}

\begingroup
\renewcommand{\thefootnote}{}
\footnotetext{$^*$Equal contribution. \quad $^\dagger$Corresponding author.}
\endgroup
\begin{abstract}
Visual reasoning often benefits from intermediate visual steps. Multimodal models can obtain them through one of two routes: generating images themselves (visual imagination) or calling external programs that return images (visual tool use).
However, existing visual reasoning models typically rely on a single route, which has two drawbacks. No route works best across all tasks, and a model cannot turn to an alternative when its current route fails.
We introduce \miha (Mind and Hand), a single model that learns both, alongside direct answering and text reasoning.
To make this possible, every route is demonstrated on the same questions, so that the choice of route is not tied to the dataset a question comes from. A small share of training trajectories also switch to the other visual route when the first one fails.
Learned this way, the routes strengthen each other, and each route usually matches or beats the same route trained alone. When the first visual step fails on a navigation benchmark, training with the switching trajectories raises the accuracy from 44.7\% to 65.2\%.
With supervised fine-tuning alone, our model achieves the highest five-benchmark average among the published models we compare with.
Reinforcement learning with only a final-answer reward then shifts its route use toward the visual routes and strengthens the routes it favors, raising this average further.
A visual reasoner need not choose between mind and hand.
\end{abstract}

\section{Introduction}
\label{sec:intro}

\begin{figure*}[t]
\centering
\includegraphics[width=\linewidth]{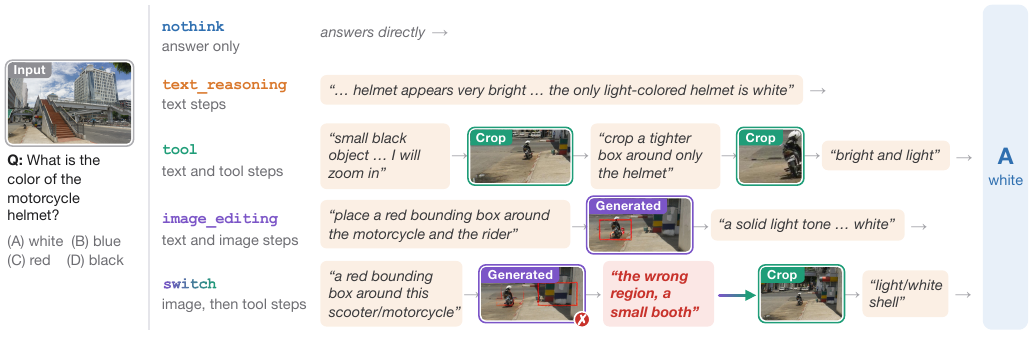}
\caption{The routes on one VStar question, one sample of our model per route. Quotes are excerpts of its reasoning; generated images are shown zoomed in. A tool step is a call (green) and the image it returns; an image step is an image the model generates (purple). Every route reaches the same answer. Our training data cover every route on the same questions (\cref{sec:data}). In the switch, the generated box lands on a booth, and the model continues by cropping.}
\label{fig:overview}
\end{figure*}

People reason about what they see with both mind and hand.
With the mind, they imagine. They rotate an object in the mind's eye to check whether two shapes match~\cite{shepard1971mental}, or picture a route before walking it.
With the hand, they act on the scene. Expert Tetris players, for example, turn a falling piece on the screen to see where it fits, instead of turning it in their heads~\cite{kirsh1994distinguishing}.
Neither is always better.
The mind can picture almost anything, but the picture can be wrong; the hand gives an exact result, but only for the actions that are available.
People therefore move between the two, handing a step to the world when doing it in the head is too hard or too unreliable~\cite{risko2016cognitive}.

Multimodal models have recently acquired a version of each, but rarely both in one model.
The mind corresponds to \emph{visual imagination}: a unified model generates the intermediate image itself, typically by editing the input, such as drawing a planned path on the input map~\cite{li2025mvot,gu2025thinkmorph}.
The hand corresponds to \emph{visual tool use}: a model calls external programs that crop, draw on, or estimate depth from the image, and reasons over the images they return~\cite{hu2024visualsketchpad,zheng2025deepeyes,wang2025pixelreasoner,lai2025minio3,song2026adareasoner}.
Existing models are trained on one of the two and cannot turn to the other, which has two drawbacks.
First, neither is best everywhere. A tool rearranges jigsaw tiles exactly, but a path across a map is easier to draw directly than to spell out as a list of moves. The better route can even differ between questions of the same task.
Second, a model with a single visual route has no visual alternative when that route fails. A tool model can only retry its tools, and an imagination model can only rely on the images it generates, even a wrong one (\cref{fig:teaser}).

We introduce \miha (Mind and Hand), a model that unifies visual imagination and visual tool use for visual reasoning.
Many questions need no intermediate image, so it also keeps the two routes that every multimodal model already has: answering directly and reasoning in text. It can thus approach the same question through any of four routes (\cref{fig:overview}).
When one visual route fails, it switches to the other mid-trajectory (\cref{fig:teaser}).

Unifying the routes requires care with the data.
Mixing existing single-route datasets ties each route to its own question source. A model then learns to pick the route from the wording of the question rather than from what the question needs.
We instead build every route on the same questions. We also add a small share of failure-driven switching trajectories, in which the model leaves a route that has failed and continues on the other.
Our model learns all of this through supervised fine-tuning, without route labels.

We evaluate our model across four visual reasoning tasks and five benchmarks, finding that visual imagination and tool use are complementary and not competing strategies. 
First, on each task, a single model learns all four reasoning routes, matching or exceeding the best single-route model on four of five benchmarks. 
Surprisingly, joint training also strengthens individual routes: when restricted to a particular route, our model outperforms its single-route counterpart in 11 of 20 comparisons and performs within one point in five more. 
Second, it learns to recover from failed visual steps by switching routes. 
On spatial navigation, it switches after 90.6\% of incorrect tool steps but only 4.3\% of correct ones. There, training with the switching trajectories raises its accuracy after an incorrect tool step from 44.7\% to 65.2\%.
Finally, training across all four tasks yields the highest five-benchmark average among the published models with complete results, using supervised fine-tuning alone. 
Reinforcement learning with only final-answer rewards further improves performance from 69.7 to 72.4, shifting the model toward more effective routes and strengthening the routes it favors.
Unifying visual imagination and tool use thus gives the model more routes to choose and switch between, and makes most of these routes stronger.

\section{Related Work}
\label{sec:related}
\definecolor{inpc}{HTML}{8E8E93}%
\newcommand{\tthumb}[3]{\tikz[baseline=(i.center)]{\node[inner sep=0pt, minimum width=\ifx\relax#3\relax 0pt\else 1.28cm\fi, fill=white] (i) {#2};\draw[#1, line width=0.9pt] (i.south west) rectangle (i.north east);\ifx\relax#3\relax\else\node[anchor=north west, inner xsep=1.6pt, inner ysep=1pt, fill=#1, text=white, font=\sffamily\bfseries\fontsize{4.6}{5}\selectfont] at (i.north west) {#3};\fi}}
\newcommand{\tcell}[1]{\begin{tabular}[c]{@{}c@{}}#1\end{tabular}}
\newcommand{\tcellL}[1]{\begin{tabular}[c]{@{}l@{}}#1\end{tabular}}
\begin{table*}[t]
\centering
\footnotesize
\setlength{\tabcolsep}{9pt}
\renewcommand{\arraystretch}{1.0}

\begin{tabular}{@{}lccc rrr l@{}}
\toprule
\multirow{2}{*}[-0.5ex]{Task} & \multirow{2}{*}[-0.5ex]{Input} & \multicolumn{2}{c}{Intermediate image} & \multicolumn{3}{c}{Training data} & \multirow{2}{*}[-0.5ex]{\tcellL{Test\\benchmarks}} \\
\cmidrule(lr){3-4}\cmidrule(lr){5-7}
 & & {\color{handc}\texttt{tool}} (hand) & {\color{mindc}\texttt{image\_editing}} (mind) & Questions & Trajectories & Switch & \\
\midrule
\tcellL{\textbf{Frozen Lake}\\{\scriptsize\color{black!60}multi-step planning}} &
\tcell{\tthumb{inpc}{\includegraphics[height=1.15cm]{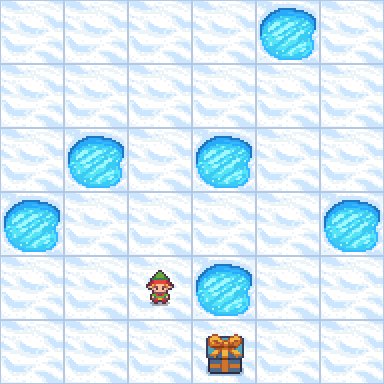}}{}} &
\tcell{\tthumb{handc}{\includegraphics[height=1.15cm]{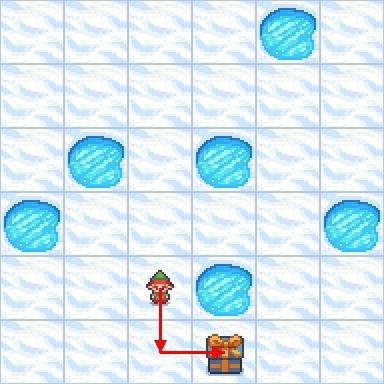}}{Draw2DPath}} &
\tcell{\tthumb{mindc}{\includegraphics[height=1.15cm]{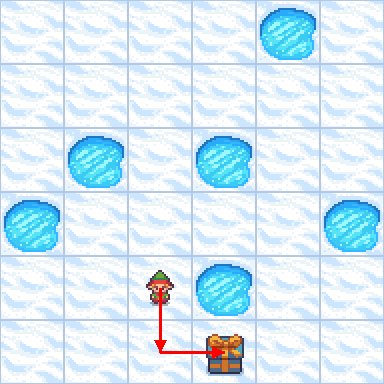}}{Generated}} &
2{,}886 & 12{,}077 & 3.6\% & VSP \\\addlinespace[3pt]
\tcellL{\textbf{Visual Search}\\{\scriptsize\color{black!60}fine-grained search}} &
\tcell{\tthumb{inpc}{\includegraphics[height=1.15cm]{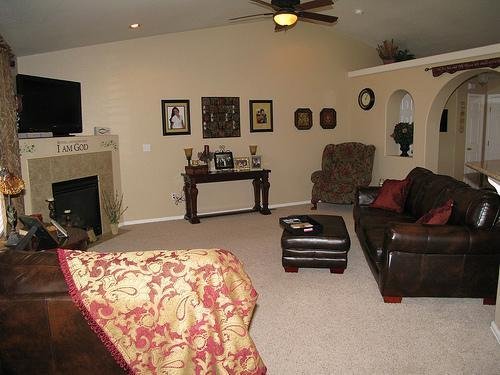}}{}} &
\tcell{\tthumb{handc}{\includegraphics[height=1.15cm]{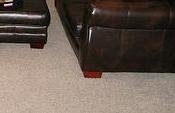}}{Crop}} &
\tcell{\tthumb{mindc}{\includegraphics[height=1.15cm]{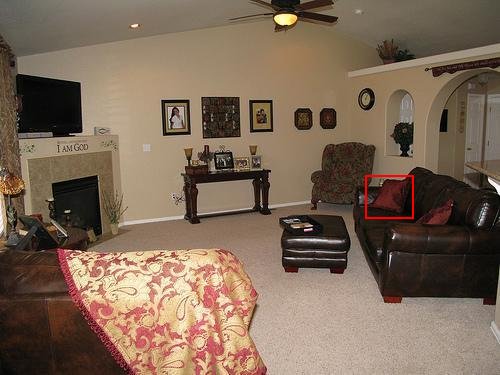}}{Generated}} &
2{,}336 & 12{,}352 & 4.2\% & VStar \\\addlinespace[3pt]
\tcellL{\textbf{Depth}\\{\scriptsize\color{black!60}relative depth}} &
\tcell{\tthumb{inpc}{\includegraphics[height=1.15cm]{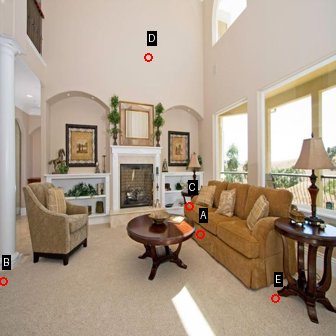}}{}} &
\tcell{\tthumb{handc}{\includegraphics[height=1.15cm]{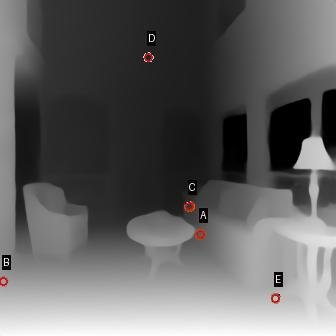}}{EstimateDepth}} &
\tcell{\tthumb{mindc}{\includegraphics[height=1.15cm]{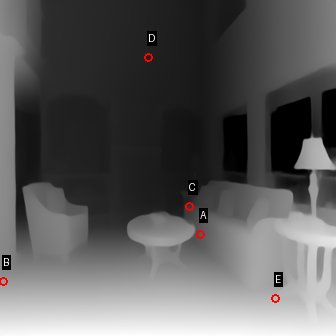}}{Generated}} &
2{,}443 & 9{,}703 & --- & HardBLINK \\\addlinespace[3pt]
\tcellL{\textbf{Jigsaw}\\{\scriptsize\color{black!60}visual composition}} &
\tcell{\tthumb{inpc}{\includegraphics[height=1.15cm]{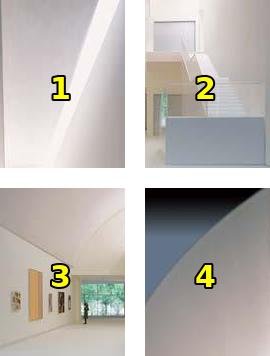}}{}} &
\tcell{\tthumb{handc}{\includegraphics[height=1.15cm]{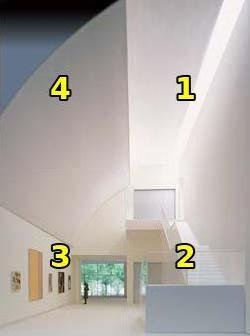}}{RearrangeTiles}} &
\tcell{\tthumb{mindc}{\includegraphics[height=1.15cm]{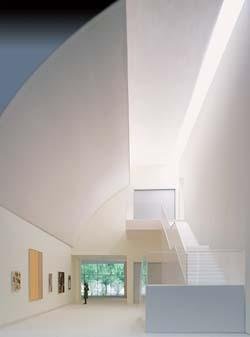}}{Generated}} &
1{,}963 & 8{,}553 & 8.8\% & \tcellL{VisPuzzle,\\BLINK-J} \\
\midrule
Total & & & & 9{,}628 & 42{,}685 & 4.0\% & \\
\bottomrule
\end{tabular}
\caption{Tasks and training data. For each task, the \texttt{tool} route calls the listed tool (Frozen Lake also uses Point to locate cells), and the \texttt{image\_editing} route generates a similar intermediate image itself. Every question has trajectories on several routes (\cref{fig:overview}); Switch is the share of switching trajectories.}
\label{tab:data}
\end{table*}

\paragraph{Visual tool use and visual imagination.}
Recent work lets multimodal models take intermediate visual steps in two ways~\cite{su2025thinking}.
With \emph{visual tool use}, a model calls external programs, for example to crop, zoom or draw, and reasons over the images they return~\cite{wu2023visual,hu2024visualsketchpad,shao2024visual,zheng2025deepeyes,wang2025pixelreasoner,zhang2025adaptive,su2025openthinkimg,lai2025minio3,song2026adareasoner}.
A more general form lets the model write code~\cite{menon2024whiteboardofthought,duan2025codeplotcot}. Early systems compose vision modules through generated programs without training~\cite{gupta2022visual,subramanian2023modular,ke2024hydra,marsili2025visual} or distill such programs into one model~\cite{hu2023visual}, and recent models write and execute image-processing code as an open-ended tool~\cite{zhao2025pyvision,wu2025vtoolr1,liu2025visual,guo2025thinking,hou2025codev,hong2025deepeyesv2}.
Free-form code lets the tool route compute more. Yet every program still takes arguments, such as a region or a sequence of moves, that the model must read off the image. Imagination produces the intermediate image without this step.
With \emph{visual imagination}, a unified model generates the intermediate image itself~\cite{li2025mvot,chern2025thinking,gu2025thinkmorph,li2025zebracot,shi2025mathcanvas}.
In both lines, a model is trained on one of the two and cannot turn to the other. ThinkMorph sometimes falls back on text-only reasoning~\cite{gu2025thinkmorph}, but it never calls a tool. Visual-OPSD~\cite{li2026visualopsd} distills it into text-only reasoning.
\miha learns both in one model, on the same questions, and can switch when one fails.

\paragraph{Multi-route visual reasoning.}
Another line lets a model vary its reasoning with the question. Such models decide when explicit reasoning is useful~\cite{wang2025ton,jiang2025r4b,huang2026avr}, when a tool call is worth making~\cite{wang2025adatoolerv}, or which of a textual and a visually grounded mode to use~\cite{li2026movt}.
Our model shares this premise and extends the set of routes to both visual imagination and visual tool use.
ToolArtist~\cite{zhao2026toolartist} combines tools with native image generation, but for image synthesis rather than for reasoning toward an answer. ReImaGin~\cite{singhi2026reimagin} lets a training-free agent call an image editor; we compare with agents of this kind.
To the best of our knowledge, no prior model learns visual imagination and visual tool use as alternative routes for the same questions, or switches between them when one fails.

\section{Unifying Visual Imagination and Tool Use}
\label{sec:method}

We train a single multimodal model, \miha, that can answer visual questions through four reasoning routes: direct answering, text reasoning, visual imagination, and tool use. It can switch between visual routes when one fails. We first formulate these routes within a unified reasoning trajectory, then construct training data that exposes the model to multiple routes on the same questions, including failure-driven switching examples. Finally, we describe how the models are trained and evaluated.

\subsection{Problem Formulation}
\label{sec:routes}

A visual question $Q$ consists of one or more images and a question about them, and the model must return an answer $a$.
Before answering, it can produce intermediate steps of three kinds.
A text step $t$ is written reasoning.
A tool step consists of a call $c$, which the model writes as text, and the image $o$ that the tool returns, such as the zoomed-in region for a crop call.
The call can be any text that a program executes. We use a fixed set of task tools (\cref{sec:data}), as do the closest tool-use models with their crop and zoom operations~\cite{zheng2025deepeyes,wang2025pixelreasoner,lai2025minio3}, so that every route can be compared on the same questions.
An image step $v$ is an image that the model generates itself, such as the input map with a path drawn on it.
The steps and the answer form a trajectory $T=(s_1,\dots,s_n,a)$, where each $s_i$ is $t$, $(c,o)$ or $v$.
A unified multimodal model~\cite{team2024chameleon,zhou2024transfusion,xie2024showo,wu2024janus,deng2025bagel} can generate both text and images, so it produces every part of $T$ except the tool results. It assigns $T$ the probability
\begin{equation}
P_\theta(T\mid Q)=P_\theta(a\mid Q,s_{1:n})\prod_{i=1}^{n}P_\theta(\hat{s}_i\mid Q,s_{<i}),
\label{eq:traj}
\end{equation}
where $\hat{s}_i$ is the generated part of step $i$, that is, $t$, $c$ or $v$.
A tool result $o$ is not generated but appended to the context, so that the later steps can read it.

The kinds of step that appear in $T$ determine how the model reasons, and we call this the route of $T$.
We consider four routes.
\texttt{nothink} has no intermediate step ($n=0$).
\texttt{text\_reasoning} has only text steps.
We keep these two routes because many questions need no intermediate image, and because they still work where neither visual route applies.
\texttt{tool}, our form of visual tool use, has text and tool steps: the model calls the tools of the task and reasons over the images they return.
\texttt{image\_editing}, our form of visual imagination, has text and image steps: the model generates an edited version of the input image and reasons over it.
The two visual routes can also be combined in a switching trajectory, which starts on \texttt{tool} or \texttt{image\_editing} and continues on the other when the first route fails (\cref{sec:data}).
We write $r(T)$ for the route of $T$, with $r(T)=\texttt{switch}$ for a switching trajectory. Since each kind of step is enclosed in its own special tokens, $r(T)$ can be read directly from a generated trajectory.
Baseline models each learn one route; our model learns all four in one set of weights. \Cref{fig:overview} shows each route, and a switch, on the same question.

\subsection{Data Collection and Synthesis}
\label{sec:data}

\paragraph{Tasks.}
We build data for four tasks that demand different kinds of visual work, with questions from existing datasets. \emph{Frozen Lake} asks for a safe path across a grid map and tests multi-step planning~\cite{gu2025thinkmorph,song2026adareasoner}. \emph{Visual Search} asks about a small object in a high-resolution image~\cite{lai2025minio3}. \emph{Depth} asks which marked point is closest to the camera~\cite{bigverdi2025perception}, and \emph{Jigsaw} asks which arrangement restores a shuffled image~\cite{gu2025thinkmorph}.
\texttt{nothink} and \texttt{text\_reasoning} take the same form on all four; \cref{tab:data} lists what the two visual routes do on each.
On Frozen Lake, Depth and Jigsaw, the two visual routes aim at the same kind of intermediate image and differ only in who produces it: an external program or the model itself.

\paragraph{Removing source--route coupling.}
Existing interleaved reasoning datasets each cover a single route and draw their questions from their own sources. ThinkMorph~\cite{gu2025thinkmorph} provides \texttt{image\_editing} trajectories on its spatial, puzzle and visual search questions, and Mini-o3~\cite{lai2025minio3} provides \texttt{tool} trajectories on high-resolution search questions.
Mixing such datasets ties each route to its question source. A model can then learn to read the route from the wording of the question, a form of shortcut learning~\cite{geirhos2020shortcut}.
We test this by training a model on a mixture of the ThinkMorph visual search data and the Mini-o3 data. It takes \texttt{image\_editing} on all 262 ThinkMorph test questions and on none of the 191 VStar questions. When we rewrite the same VStar questions in the wording of ThinkMorph, it takes \texttt{image\_editing} on 67\% of them, although only the wording has changed (details in \cref{sec:supp_rewrite}).
To remove this source--route coupling, we construct trajectories for multiple routes on the same questions, with 95.2\% of the questions covered by all four routes.
Within a task, all routes share the system prompt, question and input images, so the input does not reveal the route.

\paragraph{Failure-driven switching.}
We add switching trajectories, in which the model leaves a visual route that has failed and continues on the other visual route. For example, a route fails when a drawn path enters a hole or a crop misses the queried object. 
We identify and construct these failed attempts from the ground truth of each question.
The model never receives this information, and the tools report success even when a step fails, so the model has to find the failure in the returned image.
The model then states the problem in terms of what it sees and switches.
Switching trajectories make up 3.6--8.8\% of the trajectories on Frozen Lake, Visual Search and Jigsaw. We vary this share in \cref{sec:exp_switch}.
Wrong intermediate images, including a wrong generated image before a switch to \texttt{tool}, appear only as context and are never training targets.

\paragraph{Synthesis.}
In total, we construct 9{,}628 questions and 42{,}685 trajectories (\cref{tab:data}).
To build a trajectory, we first fix its answer and its visual steps from the ground truth. We run the tools to obtain their images and construct each \texttt{image\_editing} target from the source data. A language model then writes the reasoning text around these steps. We also remove training questions that appear in a test benchmark. More details are in \cref{sec:supp_traj}.

\subsection{Training and Evaluation}
\label{sec:forced}

\paragraph{Supervised fine-tuning.}
All models are trained with standard supervised fine-tuning, using the base model's own losses on text and on generated images.
Tool calls are trained as text, and the images that tools return are given only as context.
We train three kinds of model.
A single-route model learns one route of one task.
A multi-route model learns all routes of one task, including the switching trajectories; the routes are mixed in every training batch, and no label tells the model which route to take.
For each task, the single-route and multi-route models train for the same number of steps.
\miha learns all routes of all four tasks in one set of weights. We call the model after this stage \miha-SFT.

\paragraph{Reinforcement learning.}
\miha-SFT can take every route, but nothing in supervised training tells it which route suits a question. We therefore add a second training stage with Group Relative Policy Optimization (GRPO)~\cite{shao2024deepseekmath}. It starts from \miha-SFT and yields \miha-RL. For each question, the model samples a group of trajectories. Tool calls are executed and image steps are generated during sampling, as at inference time. The reward is binary and depends only on the correctness of the final answer. This reward can encourage the model both to choose more accurate routes and to strengthen the routes it favors.

\paragraph{Evaluation.}
In standard decoding, a multi-route model chooses its route itself, and we call its score its \emph{own choice}. This score mixes the accuracy of several routes, so we also introduce \emph{route-forced decoding}, which measures the accuracy of a multi-route model on each individual route.
To measure one route alone, we sample the model again on each question until a sample takes that route, and keep that sample (details in \cref{sec:supp_eval}).
We can then compare each route of the multi-route model with the single-route model trained on that route, on the same benchmarks.

\newcommand{\benchhead}[1]{%
 & FL & VS & Depth & \multicolumn{2}{c}{Jigsaw} \\
\cmidrule(lr){5-6}
#1 & VSP & VStar & HardBLINK & VisPuzzle & BLINK-J$^\star$ \\}

\section{Experiments}
\label{sec:experiments}

Our experiments investigate whether visual imagination and tool use are alternative reasoning strategies, or whether learning them together provides capabilities that neither offers alone. We study three research questions: Can one model learn all four reasoning routes without sacrificing the strengths of individual routes (\cref{sec:exp_routes})? Does joint training improve the accuracy of each route (\cref{sec:exp_synergy})? And can the model recover from failed visual steps by switching between imagination and tool use (\cref{sec:exp_switch})? We then evaluate whether these benefits extend across multiple tasks (\cref{sec:exp_joint}) and whether reinforcement learning can improve the model's choice of reasoning route (\cref{sec:exp_rl}).

\paragraph{Setup.}
All our models are fine-tuned from BAGEL-7B-MoT~\cite{deng2025bagel}, an open unified model that writes text and generates or edits images within one interleaved sequence. A single model can therefore take all four routes.
We evaluate Frozen Lake on the navigation part of VSP~\cite{wu2024vsp}, Visual Search on VStar~\cite{wu2024vstar}, Depth on HardBLINK~\cite{bigverdi2025perception}, and Jigsaw on VisPuzzle~\cite{gu2025thinkmorph} and the Jigsaw subset of BLINK~\cite{fu2024blink} (BLINK-J). BLINK-J is out of distribution, since it asks for a missing piece instead of an arrangement of image patches.
We report pass@1 at temperature 1. \Cref{sec:supp_data,sec:supp_setup} detail data construction, training and evaluation, and \cref{sec:supp_cases,sec:supp_case_study} show example trajectories.

\begin{figure*}[t]
\centering
\includegraphics[width=\linewidth]{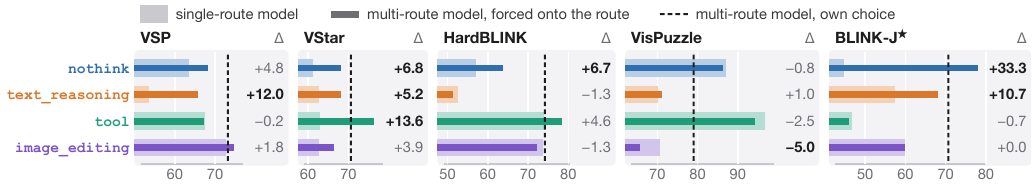}
\caption{Most routes become stronger when they are learned together. For a forced score, the multi-route model is sampled on each question until a sample takes the given route. Scores are pass@1 (\%). $\Delta$ is the forced score minus the single-route score, in bold when $|\Delta|\geq 5$. $^\star$Out of distribution.}
\label{fig:forced}
\end{figure*}

\subsection{One Model Learns All Four Routes}
\label{sec:exp_routes}

\begin{table}[t]
\centering
\footnotesize
\setlength{\tabcolsep}{2.8pt}
\begin{tabular}{@{}lccccc@{}}
\toprule
 & FL & VS & Depth & \multicolumn{2}{c}{Jigsaw} \\
\cmidrule(lr){2-2}\cmidrule(lr){3-3}\cmidrule(lr){4-4}\cmidrule(l){5-6}
Model & VSP & VStar & HardBLINK & VisPuzzle & BLINK-J$^\star$ \\
\midrule
BAGEL-7B & 0.8 & 55.5 & 23.7 & 35.0 & 67.3 \\
\texttt{nothink} & 63.5 & 61.2 & 57.0 & \underline{87.0} & 44.7 \\
\texttt{text\_reasoning} & 53.7 & \underline{62.8} & 52.7 & 70.3 & 57.3 \\
\texttt{tool} & 67.5 & \underline{62.8} & \underline{73.9} & \textbf{96.8} & 46.7 \\
\texttt{image\_editing} & \underline{72.8} & 62.6 & 73.7 & 70.8 & \underline{60.0} \\
\cmidrule(l){1-6}
Multi-route (ours) & \textbf{73.2} & \textbf{70.6} & \textbf{74.2} & 79.0 & \textbf{70.7} \\
\midrule
\multicolumn{6}{@{}l}{\textit{Route share of multi-route (\%)}} \\
\texttt{nothink} & 24.3 & 7.9 & 29.0 & 25.5 & 41.3 \\
\texttt{text\_reasoning} & 21.5 & 24.6 & 22.3 & 25.5 & 28.7 \\
\texttt{tool} & 34.7 & 46.1 & 28.2 & 28.0 & 0.0 \\
\texttt{image\_editing} & 19.5 & 21.5 & 20.4 & 21.0 & 30.0 \\
\bottomrule
\end{tabular}
\caption{Single-route models and our multi-route model on each task. The top block gives pass@1 (\%) of models fine-tuned on one task, and the bottom block gives how often the multi-route model takes each route in its first samples (a trajectory that switches routes counts as the route it starts with). On VStar, pass@1 averages eight samples. BAGEL-7B scores are from ThinkMorph~\cite{gu2025thinkmorph}, except on HardBLINK, where we measured them. $^\star$Out of distribution.}
\label{tab:single}
\end{table}

To answer if one model can learn all four routes, we compare a multi-route model with four single-route models for each task, all trained on the same questions with the same budget of steps and tokens (\cref{tab:single}). Because the multi-route model spreads this budget over four routes, each of its routes receives less training than in the corresponding single-route model. Any gain it shows therefore cannot come from more training.

\begin{figure*}[t]
\centering
\begin{minipage}[t]{0.485\linewidth}
\vspace{0pt}\centering
\includegraphics[width=\linewidth]{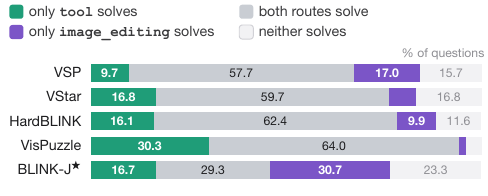}
\captionof{figure}{\texttt{tool} and \texttt{image\_editing} solve different questions. The multi-route model answers each question once forced onto \texttt{tool} and once onto \texttt{image\_editing}; colored parts are questions that only one route solves, which switching can recover. $^\star$Out of distribution.
}
\label{tab:overlap}
\end{minipage}\hfill
\begin{minipage}[t]{0.485\linewidth}
\vspace{0pt}\centering
\footnotesize\renewcommand{\arraystretch}{1.28}%
\setlength{\tabcolsep}{3.5pt}
\begin{tabular}{@{}lccccc@{}}
\toprule
 & \multicolumn{2}{c}{Switching (\%)} & \multicolumn{3}{c}{First step is a tool call (\%)} \\
\cmidrule(lr){2-3}\cmidrule(l){4-6}
 & \shortstack{training\\trajectories} & \shortstack{test\\samples} & \shortstack{first call\\wrong} & \shortstack{switch after\\wrong call} & \shortstack{switch after\\right call} \\
\midrule
VSP & 3.6 & 21.3 & 66.7 & 90.6 & 4.3 \\
VStar & 4.2 & 17.3 & 75.6 & 43.8 & 13.0 \\
VisPuzzle & 8.8 & 5.3 & 65.2 & 5.5 & 2.6 \\

\bottomrule
\end{tabular}
\captionof{table}{The model switches more often after a wrong first tool call than after a right one. Switching gives the share of training trajectories and of test samples that switch; the other columns use only the test samples whose first step is a tool call (criteria in \cref{sec:supp_switch_analysis}).}
\label{tab:switch}
\end{minipage}
\end{figure*}

\paragraph{No single route is best everywhere.}
We first ask whether a single route would be enough. Among the single-route models in \cref{tab:single}, the \texttt{tool} model is the best on VisPuzzle and HardBLINK, while the \texttt{image\_editing} model is the best on VSP and BLINK-J. On VStar, the four lie within 1.6 points of each other.
Which route wins depends on what the task asks of it. On VisPuzzle, RearrangeTiles carries out an arrangement exactly. On 398 of the 400 questions, the \texttt{tool} model renders every candidate arrangement and picks the one that looks most natural. On VSP, by contrast, the difficulty lies in specifying the tool call. Draw2DPath renders whatever moves it receives, so a wrong list of moves yields a wrong path, as happens in 66.7\% of the first tool paths of the multi-route model (\cref{tab:switch}). On BLINK-J, the question asks for a missing piece, which RearrangeTiles cannot provide, and the \texttt{tool} model was never trained on the task-specific tool for BLINK-J.

\paragraph{The multi-route model rivals the best single route.}
A model that commits to one route therefore gives up accuracy on some tasks. In contrast, the multi-route model matches the best single-route model on VSP (+0.4) and HardBLINK (+0.3) and exceeds it on VStar (+7.8) and BLINK-J (+10.7). This comparison favors the single-route side, because we pick its best route separately for each benchmark after seeing the results.
The one exception is VisPuzzle, where the multi-route model trails the \texttt{tool} model by 17.8 points; we examine this gap in \cref{sec:exp_synergy}.

\paragraph{All four routes stay in use.}

Learning four routes together could also make the model collapse onto the one that is easiest to imitate. Yet on every in-domain benchmark, the multi-route model uses all four routes in its first samples (bottom block of \cref{tab:single}; \cref{sec:supp_routes}).
On the out-of-distribution BLINK-J, a task-specific tool that pastes a candidate piece into the missing region is available at test time. Yet the model never calls it in its first samples and relies on the other three routes.
The multi-route model thus matches or exceeds the best single route on four of five benchmarks while keeping all four routes in use.

\begin{figure*}[t]
\centering
\includegraphics[width=\linewidth]{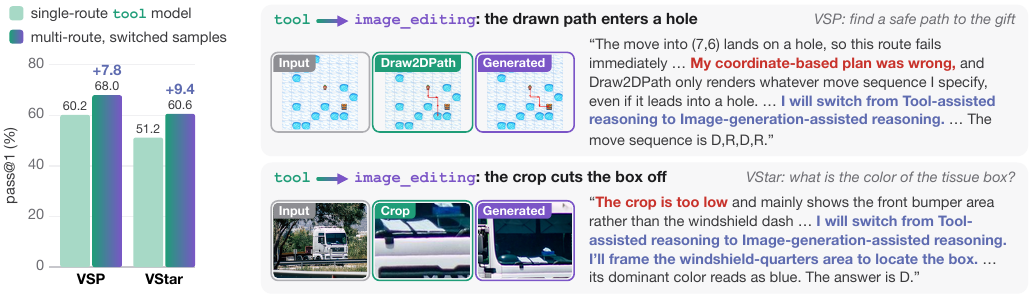}
\caption{Switching recovers failed tool steps. Left: samples that switch are more accurate than the single-route \texttt{tool} model on the same questions. Right: two switched samples; the zoomed view in the second does not occur in training, where \texttt{image\_editing} only draws boxes.}
\label{fig:switch}
\end{figure*}

\subsection{Unifying the Routes Makes Them Stronger}
\label{sec:exp_synergy}

In \cref{sec:exp_routes}, the multi-route model leads the best single-route model on VStar and BLINK-J, even though it splits the same training budget among four routes.
If each of its routes were only as accurate as the single-route model trained on it, such a lead would be unlikely.
We therefore ask whether learning the routes together makes each of them stronger.
To test this, we force the multi-route model onto each route (\cref{sec:forced}) and compare it with the single-route model trained on that route alone (\cref{fig:forced}).

\paragraph{The routes strengthen each other.}
Most routes become stronger when they are learned together. Forced onto a route, the multi-route model outperforms the single-route model of that route by more than one point in 11 of the 20 route--benchmark pairs (\cref{fig:forced}). In five more, it is within one point of it, either way.
The gains are broadest on VStar, where every forced route (66.5--76.4) is above every single-route model (61.2--62.8), and largest on BLINK-J, where forced \texttt{nothink} and \texttt{text\_reasoning} gain 33.3 and 10.7 points.
Only four pairs drop by more than one point: \texttt{text\_reasoning} and \texttt{image\_editing} on HardBLINK (both by 1.3 points) and \texttt{tool} and \texttt{image\_editing} on VisPuzzle (by 2.5 and 5.0 points).
A plausible reason is that the routes share visual skills, such as locating objects and understanding spatial layout. Learning one route may then also train the others.

\paragraph{Route choice still matters.}
The \texttt{tool} drop does not explain why the multi-route model trails the \texttt{tool} model on VisPuzzle by 17.8 points. Forced \texttt{tool} still reaches 94.3, but the model takes \texttt{tool} in only 28.0\% of its first samples.
The gap thus comes from route choice. Nothing in supervised training tells the model which route suits a question. \Cref{sec:exp_rl} asks whether reinforcement learning can.

\subsection{Switching Recovers from Failed Visual Steps}
\label{sec:exp_switch}

We next test if switching (\cref{fig:switch}) lets the model continue on the other visual route within the same trajectory.
This helps only if the two visual routes fail on different questions, the model switches after its step has failed, and switching then leads to the correct answer.

\paragraph{The two visual routes fail on different questions.}
We first check whether there is anything for switching to recover. We run the multi-route model on every question twice, once forced onto \texttt{tool} and once onto \texttt{image\_editing} (one sample each, the same runs as \cref{fig:forced}), and check which run answers correctly.
On the four in-domain benchmarks, 23.6--32.1\% of the questions are answered correctly by exactly one of the two routes (\cref{tab:overlap}). The less accurate route also contributes. On HardBLINK, 9.9\% of the questions are answered correctly by \texttt{image\_editing} alone.
A trajectory that stays on one route loses these questions whenever it starts on the wrong one. Switching can win them back, but only if the model switches at the right moment.

\paragraph{The model switches mainly after a visual step fails.}

We next ask when the model switches.
Most of the switching samples that start with \texttt{tool} begin with a wrong step (\cref{tab:switch}).
The model switches after most of these wrong steps but rarely after a right one. For example, it switches after 90.6\% of the wrong first paths and only 4.3\% of the right ones on VSP, and VStar shows the same pattern (\cref{tab:switch}).
Switching is therefore targeted and not random.

\paragraph{Switched samples end correctly more often.}
Switching at the right moment helps only if the new route then succeeds, and it usually does. On the questions where the multi-route model switches, we compare its switched samples with the single-route \texttt{tool} model, which cannot switch. The switched samples are 7.8 points more accurate on VSP, where the gap on all other questions is 5.1 points, and 9.4 points more accurate on VStar (\cref{fig:switch}, left).

\paragraph{Switching is learned from few examples and generalizes.}
All three conditions for switching to help are therefore met. We next examine how the model acquires this behavior.
Switching trajectories make up only about 4\% of the Frozen Lake and Visual Search training data, yet about one fifth of the VSP and VStar samples switch (\cref{tab:switch}).
VisPuzzle is the exception. Although 8.8\% of its training trajectories switch, only 5.3\% of its samples do.
After a wrong first tool call, the model calls the tool again in 69 of 73 samples, and 68 of these end correctly, so it rarely needs to switch.
Training with switching trajectories raises the VSP accuracy after a wrong first path from 44.7\% to 65.2\%, and half of them already reach 60.3\% (\cref{sec:supp_switch_ratio}).

The model also switches in ways it was never shown. In training, a switch follows a missed crop or a failed path, one that stops short of the goal, passes it or enters a hole. At test time, the model also switches after failures that training never shows, such as a VSP path that leaves the map (\cref{sec:supp_switch_analysis}). Of the 138 wrong first paths on VSP, 15 leave the map. The model switches after 14 of them, and 11 of these samples end with the correct answer. In Visual Search training, \texttt{image\_editing} only draws a box on the full image. Yet at test time, it sometimes generates a zoomed view of a region instead, which enlarges the object like a crop but needs no coordinates (\cref{fig:switch}, bottom right). At least 113 VStar trajectories contain such a view, and 108 of them follow a crop. Several switches in a row never occur in training either, yet they appear in 15 of the 1{,}528 VStar trajectories, 9 of them correct.

\subsection{Main Results}
\label{sec:exp_joint}

We now move from one task to all four.
\miha-SFT learns every route of every task in one set of weights (\cref{sec:forced}).
It sees 75\% of the questions of each task. The rest are held out, and the reinforcement learning of \cref{sec:exp_rl} draws part of its training questions from them.
We first compare \miha-SFT with the four multi-route models of \cref{sec:exp_routes}, each trained on one task, and then with published models and training-free agents (\cref{tab:external}). \Cref{sec:exp_rl} examines what reinforcement learning adds (\miha-RL).

\begin{table}[t]
\centering
\footnotesize
\setlength{\tabcolsep}{1.5pt}
\newcommand{\dg}{\rlap{$^\ddagger$}}\newcommand{\pz}{\phantom{0}}
\newcommand{\grp}[1]{\multicolumn{8}{@{}l}{\textit{#1}} \\}
\newcommand{\hd}[1]{{\scriptsize #1}}
\newcommand{\gr}[1]{\textcolor{black!50}{#1}}
\begin{tabular}{@{}llcccccc@{}}
\toprule
 & & \hd{FL} & \hd{VS} & \hd{Depth} & \multicolumn{2}{c}{\hd{Jigsaw}} & \\
\cmidrule(lr){3-3}\cmidrule(lr){4-4}\cmidrule(lr){5-5}\cmidrule(lr){6-7}
\hd{Model} & \hd{Train} & \hd{VSP} & \hd{VStar} & \hd{\shortstack{Hard\\BLINK}} & \hd{\shortstack{Vis\\Puzzle}} & \hd{\shortstack{BLINK-\\J$^\star$}} & \hd{Avg.} \\
\midrule
\grp{No intermediate image}
GPT-5 & n/a & 57.3 & 71.7 & 55.4 & 78.0 & \underline{77.3} & 68.0 \\
Gemini 2.5 Flash & n/a & 59.3 & 70.7 & 53.8 & 47.0 & 66.0 & 59.4 \\
Qwen2.5-VL-7B & --- & \pz2.2 & 76.4 & 44.6 & 34.8 & 59.3 & 43.5 \\
Qwen2.5-VL-72B & --- & 41.8 & \underline{85.9} & 53.2 & 40.0 & 61.3 & 56.5 \\
BAGEL-7B & --- & \pz0.8 & 55.5 & 23.7 & 35.0 & 67.3 & 36.5 \\
\midrule
\grp{Visual imagination}
ThinkMorph & SFT & \underline{75.8} & 67.0 & 50.0 & 79.0 & 72.0 & 68.8 \\
Visual-OPSD$^\P$ & OPD & \textbf{85.8} & 64.9 & --- & 86.0 & \underline{77.3} & --- \\
\midrule
\grp{Visual tool use}
AdaReasoner & SFT+RL & 63.0 & 70.7 & 28.5 & 33.0 & \textbf{88.0} & 56.6 \\
DeepEyes & RL & \pz9.0 & 84.8 & 43.8 & 34.8 & 50.7 & 44.6 \\
Pixel-Reasoner & SFT+RL & 12.7 & 83.8 & 41.9 & 37.3 & 59.3 & 47.0 \\
Mini-o3 & SFT+RL & \pz2.0 & \textbf{87.4} & 39.8 & 36.5 & 17.3 & 36.6 \\
\midrule
\grp{Task tools and an external editor$^\S$}
BAGEL+BAGEL & none & \pz3.7 & 40.3 & 24.5 & 18.0 & 37.3 & 24.8 \\

Qwen3.5-9B+QIE & none & 56.8 & 68.6 & 51.1 & 48.3 & 64.7 & 57.9 \\
\midrule
\grp{Visual imagination and visual tool use}
\miha-SFT & SFT & 63.5 & 69.1 & \underline{61.8} & \underline{87.5} & 66.7 & \underline{69.7} \\
\miha-RL & SFT+RL & 64.2 & 70.5 & \textbf{71.5} & \textbf{95.8} & 60.0 & \textbf{72.4} \\
\midrule
\multicolumn{8}{@{}l}{\gr{\textit{Reference: a larger training-free agent}$^\S$}} \\
\gr{Qwen3.8-27B+QIE} & \gr{none} & \gr{94.0} & \gr{92.7} & \gr{65.9} & \gr{90.5} & \gr{93.3} & \gr{87.3} \\
\gr{\quad tools only} & \gr{none} & \gr{95.5} & \gr{96.9} & \gr{70.7} & \gr{94.8} & \gr{95.3} & \gr{90.6} \\
\bottomrule
\end{tabular}
\caption{Comparison with published models and training-free agents. FL and VS stand for Frozen Lake and Visual Search, and OPD for on-policy self-distillation. Open models have 7B parameters unless the name says otherwise. On VStar, pass@1 of \miha-SFT and \miha-RL averages eight samples. $^\P$Generates no image at inference. $^\S$Training-free, with our task tools. $^\star$Out of distribution.}
\label{tab:external}
\end{table}

\paragraph{A single model learns all four tasks.}

Does learning four tasks in one model cost accuracy? Over the five benchmarks, \miha-SFT averages 69.7, 3.8 points below the 73.5 of the four single-task multi-route models of \cref{tab:single}.
It is better on VisPuzzle and lower on the other four benchmarks.
The largest drop is on HardBLINK, from 74.2 to 61.8.
Learning the four tasks together also keeps every route in use. Each route is used in at least 17.3\% of the first samples of \miha-SFT on every in-domain benchmark (\cref{fig:rl_routes}), counting switching samples as \texttt{tool}. One set of weights can therefore serve all four tasks without giving up any route, though at some cost in accuracy.

\paragraph{\miha-SFT has the highest five-benchmark average, even against GPT-5.}
Among published models with all five scores, \miha-SFT has the highest average, 69.7, ahead of ThinkMorph (68.8) and GPT-5 (68.0).
It reaches this average with supervised fine-tuning alone, whereas the tool-use models rely on reinforcement learning.
It leads only on HardBLINK and VisPuzzle, but it has no weak benchmark. Its lowest score, 61.8, is higher than the lowest score of any of these models.
Models with one visual route are strong where that route fits and weak elsewhere. The tool-use models reach up to 87.4 on VStar but at most 37.3 on VisPuzzle.
ThinkMorph shares our base model but only imagines. It reaches 75.8 on VSP but only 50.0 on HardBLINK, 11.8 points below \miha-SFT.
On VStar, the five strongest models are Qwen2.5-VL or are fine-tuned from it. Qwen2.5-VL-7B alone scores 76.4, against 55.5 for our base model, BAGEL-7B.
Combining imagination and tool use thus lets one model avoid the weak spots of each route.

\paragraph{Training-free agents trail \miha-SFT at a comparable scale.}
Instead of training a model, one could also give an existing model the tools and an image editor. Following ReImaGin~\cite{singhi2026reimagin}, we give a reasoning model our task tools and an external editor.\footnote{The agent rarely uses the editor on its own, so we require its first action to be an edit toward the target of our \texttt{image\_editing} route.}
We first test this agent with a reasoner of similar size to \miha. One version pairs Qwen3.5-9B with Qwen-Image-Edit-2511 (QIE, 20B) as the editor. Another uses BAGEL-7B as both reasoner and editor. Both trail \miha-SFT on all five benchmarks.
With Qwen3.8-27B, a larger reasoner, the agent outperforms \miha-SFT (gray rows; \cref{sec:supp_agents}). Yet it reports a failed edit on 73--74\% of the questions on VSP, HardBLINK and VisPuzzle, and it scores higher still without the editor.
The external editor thus brings this agent no benefit. The \texttt{image\_editing} route that the multi-route model learns instead solves questions that \texttt{tool} misses, and lets the model recover from failed tool steps (\cref{sec:exp_switch}).

\subsection{Reinforcement Learning Strengthens the Routes It Favors}
\label{sec:exp_rl}

\begin{figure}[t]
\centering
\includegraphics[width=\linewidth]{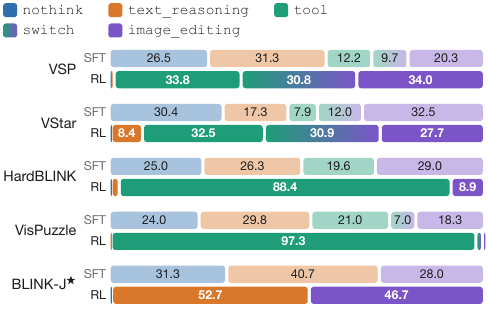}
\caption{Reinforcement learning moves route use from \texttt{nothink}, and on in-domain benchmarks from \texttt{text\_reasoning}, to the visual routes. Each bar gives the route shares (\%) among the first samples of \miha-SFT (light) or \miha-RL (dark). Segments marked \texttt{switch} are trajectories that use both \texttt{tool} and \texttt{image\_editing}. $^\star$Out of distribution.}
\label{fig:rl_routes}
\end{figure}

\begin{figure}[t]
\centering
\includegraphics[width=\linewidth]{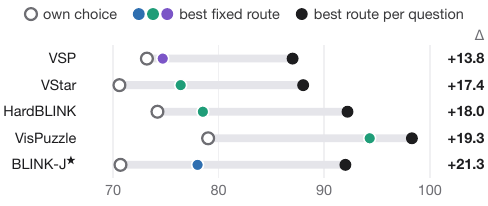}
\caption{For the single-task multi-route models of \cref{tab:single}, own choice trails the best fixed route, and both trail the best route per question. Best fixed route is the most accurate forced route, in its color. Best route per question credits a question that any forced route solves. $\Delta$ is best route per question minus own choice. Scores are in \%. $^\star$Out of distribution.}
\label{fig:route_gap}
\end{figure}

After supervised fine-tuning, \miha-SFT does not always favor its most accurate route. On VisPuzzle, \texttt{tool} is the most accurate route, yet \miha-SFT uses only \texttt{tool} in 21.0\% of its first samples (\cref{fig:rl_routes}). This is close to the 22.8\% share of \texttt{tool} trajectories in its Jigsaw training data.
Better route choice would pay off. We measure this on the single-task multi-route models of \cref{sec:exp_routes}. Across all five benchmarks, their own choice
falls below their best fixed route, the most accurate forced route (\cref{fig:route_gap}).
Both fall below the best route per question, which counts a question as solved if any forced route answers it correctly.
This upper bound on route choice exceeds their own choice by 13.8 to 21.3 points.
They thus have routes that solve these questions but do not yet choose them.
\miha-SFT, where reinforcement learning starts, also falls 3.3 and 7.8 points below forced \texttt{tool} on HardBLINK and VisPuzzle (\cref{tab:supp_rl_forced}).
We therefore ask whether reinforcement learning can teach this choice.

\paragraph{Setup.}
\label{sec:rl}
Starting from \miha-SFT, we train \miha-RL with GRPO on 12{,}178 questions (details in \cref{sec:supp_rl}) and compare the two models.

\paragraph{Reinforcement learning raises accuracy and shifts route use.}
\miha-RL raises the five-benchmark average of \miha-SFT from 69.7 to 72.4 (\cref{tab:external}).
It improves on all four in-domain benchmarks, by 9.7 points on HardBLINK, 8.3 on VisPuzzle, 1.4 on VStar and 0.7 on VSP.
It falls by 6.7 points only on BLINK-J, which is out of distribution.
Route use shifts on every benchmark (\cref{fig:rl_routes}).
\texttt{nothink} falls below 5\% of the first samples, and the two visual routes together grow on all five benchmarks.
On HardBLINK and VisPuzzle, the model moves to the best single route, \texttt{tool} (\cref{tab:single}).
The share of samples that use only \texttt{tool} rises from 19.6\% to 88.4\% on HardBLINK and from 21.0\% to 97.3\% on VisPuzzle.
These two benchmarks gain the most accuracy.
A reward on the final answer alone can thus move the model toward the route that works best on a task.

On VSP and VStar, in contrast, the model keeps both visual routes and switches between them more often.
After reinforcement learning, \texttt{tool} alone and \texttt{image\_editing} alone each still take 27.7--34.0\% of the samples on these two benchmarks (\cref{fig:rl_routes}).
Switching rises from 9.7\% to 30.8\% of the samples on VSP and from 12.0\% to 30.9\% on VStar.
On these two benchmarks, reinforcement learning therefore does not settle on a single route but makes more use of switching (\cref{sec:exp_switch}).

\begin{figure}[t]
\centering
\includegraphics[width=\linewidth]{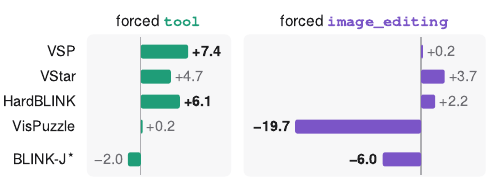}
\caption{Reinforcement learning strengthens the routes it favors on in-domain benchmarks. \miha-SFT and \miha-RL are forced onto \texttt{tool} and onto \texttt{image\_editing}. Each bar gives $\Delta$, the pass@1 (\%) of \miha-RL minus that of \miha-SFT, in bold when $|\Delta|\geq5$. $^\star$Out of distribution.}
\label{fig:rl_forced}
\end{figure}

\paragraph{Routes used more often also become stronger on in-domain benchmarks.}
A higher pass@1 can come from stronger routes or from better route choice.
To separate the two, we force \miha-SFT and \miha-RL onto \texttt{tool} and \texttt{image\_editing}.
On the in-domain benchmarks, a route that \miha-RL uses more often also scores higher when forced (\cref{fig:rl_forced}).
\miha-RL uses \texttt{tool} more often on all four of them, and forced \texttt{tool} rises on each.
On VSP and VStar, more trajectories of \miha-RL contain an \texttt{image\_editing} step, and forced \texttt{image\_editing} rises by 0.2 and 3.7 points.
In contrast, on VisPuzzle, \miha-RL rarely takes \texttt{image\_editing}, and forced \texttt{image\_editing} falls by 19.7 points.
\miha-RL thus gains from stronger routes, not only from route choice.

\section{Conclusion}
\label{sec:conclusion}

\miha learns four reasoning routes in one set of weights: direct answering, text reasoning, visual tool use and visual imagination.
Our results suggest that visual imagination and visual tool use complement rather than compete with each other. The two visual routes solve different questions. Learning them together does not dilute them and often makes them stronger, and a failure on one can be recovered on the other.
Unifying them, however, depends on how the training data pair routes with questions. When each route comes from its own dataset, a model learns to pick the route from the wording of the question. We therefore build every route on the same questions, so that the input no longer reveals the route.
With supervised fine-tuning alone, our model has the highest five-benchmark average among the published models we compare with. Reinforcement learning with a reward on the final answer alone then shifts its route use toward the visual routes and strengthens the routes it favors, raising this average further.
A visual reasoner therefore need not choose between mind and hand.

\paragraph{Limitations and future work.}
First, our model does not always take the route that suits a question best. Our reward depends only on the final answer, so it favors a route only indirectly. Rewarding the choice of route more directly, for example by accounting for the cost of each route, is a natural next step.
Second, our study covers four tasks, each with a small set of task-specific tools. Reinforcement learning on these tasks also lowers accuracy on the out-of-distribution BLINK-J. The tool route could be extended to open-ended tools, such as code written by the model itself, and to more tasks and benchmarks. Training on more varied questions may also let the gains of reinforcement learning carry over to new tasks.
Third, one model for all four tasks does not yet match the single-task models everywhere. Scaling the data and the model might close this gap.

\newpage
\section*{LLM Usage Statement}

We used Claude (Anthropic) in code development and language refinement of this manuscript.
For code, it assisted with implementation and debugging; for the manuscript, it assisted with language and grammar refinement. We also used GPT (OpenAI) in training data synthesis. The research ideas, methodology, experimental design, analysis and conclusions were developed and verified by the authors.

{
    \small
    \bibliographystyle{ieeenat_fullname}
    \bibliography{main}
}

\clearpage
\maketitlesupplementary
\appendix

\section{Data Construction}
\label{sec:supp_data}

\subsection{Tasks and Tools}
\label{sec:supp_tasks}
\emph{Frozen Lake} shows a grid map, from $3{\times}3$ to $8{\times}8$, with a start, a goal and holes, and asks for the shortest sequence of moves that avoids the holes; a small part of the questions asks whether a given path is safe.
Its questions come from the spatial-navigation data of ThinkMorph~\cite{gu2025thinkmorph} and the VSP training data of AdaReasoner~\cite{song2026adareasoner}.
\emph{Visual Search} asks about a small object in a high-resolution image, such as its color, its text or its position relative to another object, and expects a free-form answer; the questions come from the cold-start data of Mini-o3~\cite{lai2025minio3}.
\emph{Depth} marks two to five points on an ADE20K~\cite{zhou2017ade20k} image and asks which point is closest to the camera. Of its questions, 481 come from AURORA~\cite{bigverdi2025perception}, whose labels are computed with Depth Anything~\cite{yang2024depthanything}. We build the others in the same way.
\emph{Jigsaw} shows an image cut into numbered, shuffled tiles and asks which of two or four arrangements restores it; the questions come from ThinkMorph~\cite{gu2025thinkmorph}.
Each task has its own tools: Point and Draw2DPath locate cells and draw a path on the map, Crop zooms into a region, EstimateDepth returns a depth map from the small Depth Anything model, and RearrangeTiles assembles the tiles in a given order.

\subsection{Route Coverage and Question Rewriting}
\label{sec:supp_pilot}
\Cref{tab:supp_counts} lists the trajectories of each route; \cref{tab:data} gives the totals.

\begin{table}[h]
\centering
\footnotesize
\setlength{\tabcolsep}{3.4pt}
\begin{tabular}{@{}lrrrrrr@{}}
\toprule
Task & Questions & \texttt{nothink} & text & \texttt{tool} & edit & switch \\
\midrule
\multicolumn{7}{@{}l}{\textit{Single-task models: all questions}} \\
Frozen Lake & 2{,}886 & 2{,}886 & 2{,}886 & 2{,}986 & 2{,}886 & 433 \\
Visual Search & 2{,}336 & 2{,}322 & 2{,}322 & 4{,}356 & 2{,}838 & 514 \\
Depth & 2{,}443 & 2{,}443 & 2{,}441 & 2{,}387 & 2{,}432 & 0 \\
Jigsaw & 1{,}963 & 1{,}963 & 1{,}938 & 1{,}945 & 1{,}957 & 750 \\
\midrule
Total & 9{,}628 & 9{,}614 & 9{,}587 & 11{,}674 & 10{,}113 & 1{,}697 \\
\midrule
\multicolumn{7}{@{}l}{\textit{\miha-SFT: 75\% of the questions of each task}} \\
Frozen Lake & 2{,}165 & 2{,}165 & 2{,}165 & 2{,}239 & 2{,}165 & 310 \\
Visual Search & 1{,}751 & 1{,}741 & 1{,}741 & 3{,}259 & 2{,}122 & 368 \\
Depth & 1{,}829 & 1{,}829 & 1{,}827 & 1{,}788 & 1{,}823 & 0 \\
Jigsaw & 1{,}472 & 1{,}472 & 1{,}451 & 1{,}459 & 1{,}467 & 562 \\
\midrule
Total & 7{,}217 & 7{,}207 & 7{,}184 & 8{,}745 & 7{,}577 & 1{,}240 \\
\bottomrule
\end{tabular}
\caption{Trajectories per route (text: \texttt{text\_reasoning}; edit: \texttt{image\_editing}). Switch trajectories change once between \texttt{tool} and \texttt{image\_editing}. The lower block lists the training data of \miha-SFT (\cref{sec:exp_joint}).}
\label{tab:supp_counts}
\end{table}

A question can have several \texttt{tool} or \texttt{image\_editing} trajectories, and 9{,}169 of the 9{,}628 questions have all four routes.
The single-task models in \cref{tab:single} use the full training dataset.
In contrast, \miha-SFT is jointly trained on 75\% of the questions from each task (\cref{sec:exp_joint}).
The lower block of \cref{tab:supp_counts} lists the resulting 7{,}217 questions and 31{,}953 trajectories.
Each training step of \miha-SFT uses a global batch of 64 trajectories, whereas the single-task models pack randomly drawn trajectories into up to 32{,}768 tokens per GPU and step (\cref{sec:supp_train}).

The Depth data have 2{,}443 questions: the 481 AURORA questions and 1{,}962 further questions built in the same way.
Each further question marks points on an ADE20K image, and its answer is computed with Depth Anything.
We keep a question only if Depth Anything V2-Large gives the same answer. A language model that does not see the answer must also reach it within three attempts.
The images of the further questions are not among the AURORA images and pass the overlap check of \cref{sec:supp_traj}.

\subsubsection{Question Rewriting}
\label{sec:supp_rewrite}
\begin{figure}[t]
\centering
\begin{minipage}[t]{0.325\linewidth}\centering
\includegraphics[width=\linewidth]{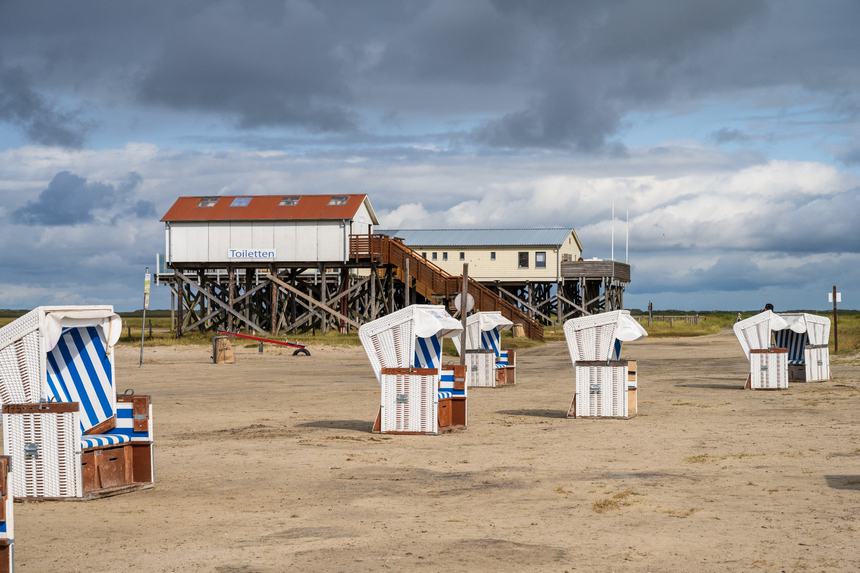}\\[2pt]
{\footnotesize Input\par}
\end{minipage}\hfill
\begin{minipage}[t]{0.325\linewidth}\centering
\includegraphics[width=\linewidth]{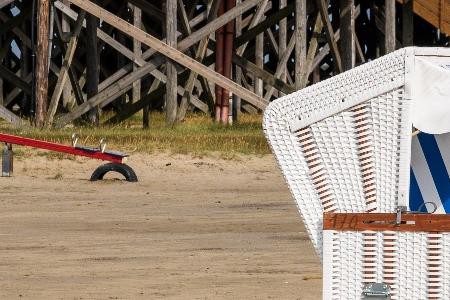}\\[2pt]
{\footnotesize Question:``What is the color of the seesaw?''\\ \footnotesize Route: \texttt{tool}\\ Answer: red\par}
\end{minipage}\hfill
\begin{minipage}[t]{0.325\linewidth}\centering
\includegraphics[width=\linewidth]{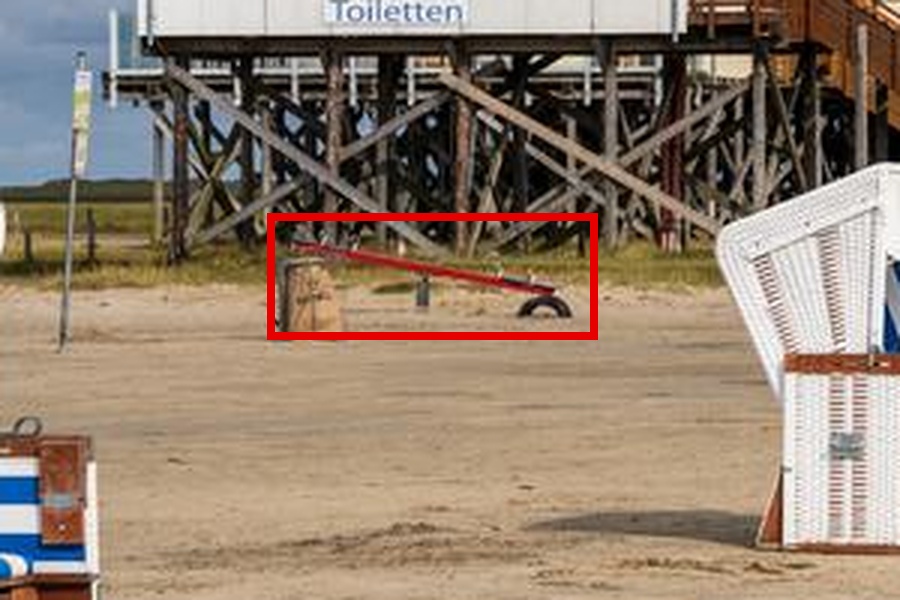}\\[2pt]
{\footnotesize Question: ``What is the red object in this image?''\\ \footnotesize Route: \texttt{image\_editing}\\ Answer: seesaw\par}
\end{minipage}
\vspace{3pt}
\caption{Rewriting a question changes the route. On one VStar image, a model trained on mixed single-route datasets crops the seesaw for the original question and generates an image for the rewritten one. The third panel marks the seesaw on the input image, shown zoomed in.}
\label{fig:supp_rewrite}
\end{figure}
The model in the question-rewriting experiment of \cref{sec:data} is trained on a direct mixture of two existing datasets.
All of its \texttt{image\_editing} trajectories come from the visual search data of ThinkMorph, and all of its \texttt{tool} trajectories come from Mini-o3.
Unlike in our data, no question is paired with both routes.
The model is trained on 10{,}889 trajectories, of which 6{,}291 take \texttt{image\_editing}, 3{,}908 take \texttt{tool} and 690 answer directly.

The resulting model never uses one of its two visual routes on VStar.
With greedy decoding, it takes \texttt{tool} on 169 of the 191 VStar questions and \texttt{image\_editing} on none of them.
Yet the model has learned \texttt{image\_editing}, since it takes this route on all 262 ThinkMorph test questions.
Like the ThinkMorph questions, VStar questions ask about small objects in large images.
We therefore examine why the model avoids \texttt{image\_editing} on VStar.

A likely cause is the style of the questions, which differs markedly between the two training sources.
In the ThinkMorph style, a question gives a property and asks which object has it, such as ``What is the red object in this image?''.
In the Mini-o3 style, a question names an object and asks for one of its properties, such as ``What is the color of the napkin?''.
VStar questions take the Mini-o3 form, such as ``What is the color of the seesaw?''.
We therefore hypothesize that the model has learned to choose its route by the style of the question.

To test this hypothesis, we rewrite all 191 VStar questions into the ThinkMorph style and keep the images unchanged.
Each rewritten question gives the property and asks for the object.
For example, ``What is the color of the seesaw?'' becomes ``What is the red object in this image?'' (\cref{fig:supp_rewrite}).
We rewrite the questions with GPT 5.2 and check by hand that each rewritten question can be answered from its image.
If question style does not affect the route, the model should still avoid \texttt{image\_editing} on the rewritten questions.

The rewriting instead moves most questions to \texttt{image\_editing}.
Its share rises from 0\% on the original VStar questions to 67\% on the 191 rewritten questions.
The model and the images are the same in both cases, and decoding is greedy.
The change of route therefore comes from the question and not from the image or from sampling.
This result confirms that a model trained on the direct mixture learns to route by question style.
Such a shortcut is what our data construction in \cref{sec:data} aims to remove, by building several routes on the same question.

\subsection{Trajectory Construction}
\label{sec:supp_traj}
Each trajectory combines parts that can be verified with reasoning text that connects them.
We first fix the verifiable parts, then add the text, and finally check the whole trajectory.

\paragraph{Fixed parts.}
Every part that can be verified comes from our code or from the source data.
These parts are the question, the answer, every tool call with the image it returns, and every target image of \texttt{image\_editing}.
The returned images come from running the tools.
The target images are rendered by our code or taken from the source data, and no generative model draws them.
A target image shows the path on the map for Frozen Lake, a box around the queried object for Visual Search, the depth map with the marked points for Depth, and the assembled image for Jigsaw.

\paragraph{Reasoning text.}
Some sources already provide reasoning for a route, and we keep it.
These are the tool rollouts of Mini-o3, and the text and \texttt{image\_editing} reasoning of ThinkMorph for Jigsaw and part of Frozen Lake.
For all other trajectories, a language model (GPT-5.2) writes the text around the fixed parts.
It sees the answer, so that the reasoning stays correct, but it is asked not to reveal it.
It cannot change any action, coordinate, image or answer.

\paragraph{Checks.}
Every trajectory then passes automatic checks of its answer and its format, and must load correctly for training.
Trajectories that fail are rewritten or dropped.

\paragraph{Overlap with the test benchmarks.}
We also make sure that no training question appears in a test benchmark.
We compare the training images with the images of every test benchmark through perceptual hashing.
For Frozen Lake, we also decode each map and compare it under all eight rotations and flips.
We removed the 15 Jigsaw and 111 Frozen Lake training questions that matched test questions, and no matches remain.

\subsection{Switching Between Tool and Image Editing}
\label{sec:supp_switch}
This section describes how we build the switching trajectories of \cref{sec:data} on each task.
We construct each failure from the ground truth of the question, such as the map or the correct option, or take it from failed rollouts.
The model states the switch in one fixed sentence (\eg, ``I will switch from Tool-assisted reasoning to Image-generation-assisted reasoning.'') and continues on the other route to the correct answer.
Depth has no switch data.

\paragraph{Frozen Lake.}
For a switch from \texttt{tool} to \texttt{image\_editing}, we plan a first path that fails on the true map in one of three ways.
It enters a hole, stops short of the goal, or moves past the goal.
The tool draws this path, and the model checks the drawing square by square until it reaches the problem.
It then switches, generates the shortest safe path on the map, and reads the moves from it.
For the opposite switch, the model first sketches a direct path toward the goal that crosses one hole.
It notices the hole in its sketch, switches, and plans a new path with the tools.

\paragraph{Visual Search.}
Switches from \texttt{tool} to \texttt{image\_editing} start from Mini-o3 rollouts in which a crop misses the queried object and the rollout crops again.
We keep the rollout up to the crop that misses the object.
The model then switches and generates the image with the queried object highlighted.
Switches in the other direction start from a highlighted image in which the object is still too small to read, followed by a crop from the same rollouts.

\paragraph{Jigsaw.}
Two adjacent tiles form a join, and a join is correct if the correct arrangement contains the same join.
We use only wrong options whose wrong joins are clearly visible as broken seams, judged by the color difference across each join.
For a switch from \texttt{tool} to \texttt{image\_editing}, the tool first assembles a wrong option.
From the returned image, the model reads which joins continue and which break, and rules out the options that contain a broken join or lack a continuous one.
It then switches and generates the assembled picture to check the options that remain.
For the opposite switch, the model first sketches the picture of a wrong option, which keeps some correct joins or has only broken ones.
It rules out options by these joins, switches, and assembles the remaining options with the tool in letter order until the result shows no broken seam.

\section{Experimental Setup}
\label{sec:supp_setup}

\subsection{Training}
\label{sec:supp_train}
All models are fine-tuned from BAGEL-7B-MoT~\cite{deng2025bagel}, which has 7B active and 14B total parameters.
Training updates both experts of the language model and keeps the ViT and VAE encoders frozen.
We keep the two training losses of BAGEL~\cite{deng2025bagel}.
Text tokens, including tool calls and the special tokens that mark each step, are trained with next-token prediction and the cross-entropy loss $\mathcal{L}_{\text{CE}}$.
A generated image is trained with rectified flow.
The VAE latent $z$ of the target image is mixed with Gaussian noise $\epsilon$ as $z_t=(1-t)\,z+t\,\epsilon$.
The time is $t=\sigma(u)$, where $\sigma$ is the sigmoid and $u\sim\mathcal{N}(0,1)$ is drawn once per image.
From $z_t$, $t$ and the preceding context, the generation expert predicts the velocity $\epsilon-z$.
With $v_\theta(z_t,t)$ denoting this prediction, the loss is $\mathcal{L}_{\text{MSE}}=\lVert v_\theta(z_t,t)-(\epsilon-z)\rVert^2$, averaged over the latent tokens.
Each generated image thus enters the sequence twice: as noised VAE tokens, on which $\mathcal{L}_{\text{MSE}}$ is computed, and as clean VAE and ViT tokens, which later steps attend to instead of the noised ones.
Input images and the images returned by tools appear only as clean VAE and ViT tokens and carry no loss, as do wrong intermediate images in switching trajectories.
The total loss is $\mathcal{L}=\mathcal{L}_{\text{CE}}+\lambda\,\mathcal{L}_{\text{MSE}}$ with $\lambda=1$.

We use AdamW~\cite{loshchilov2017decoupled} with a learning rate of $10^{-5}$ and a cosine schedule, on four H100 GPUs, each packing randomly drawn trajectories into up to 32{,}768 tokens per step, and resize images to 384 pixels for the VAE and 224 for the ViT.
The loss is averaged over tokens.
Because a multi-route model learns several routes at once, the way trajectories are drawn into each step matters: if trajectories were grouped by route, consecutive steps would see one route at a time, and the routes seen last would be favored at the end of training.
We therefore shuffle the trajectories of all routes together and draw each step at random, so that every trajectory, whatever its route, has the same chance of appearing in any step, and each step mixes the routes in proportion to the data.
The single-route models are trained in the same way.

Within a task, the single-route models and the multi-route model train from BAGEL-7B-MoT for the same number of steps, 3{,}000 on every task.
All models use a context limit of 16{,}384 tokens and are evaluated at their last checkpoint.
\miha-SFT trains on the data of all four tasks for 5 epochs, which takes about 11 hours on four H100 GPUs.
Its batches differ from those of the single-task models: each step uses 64 trajectories.
The learning rate is a constant $2\times10^{-5}$ after 10 warmup steps.

\subsection{Reinforcement Learning}
\label{sec:supp_rl}
Reinforcement learning starts from \miha-SFT (\cref{tab:external}).
Each rollout samples 64 groups of 16 trajectories at temperature 1 and is split into 8 updates of 8 groups each.
A trajectory has at most 12 rounds and at most 2{,}048 new tokens per round.
The tools and the answer extraction are those of the evaluation (\cref{sec:supp_eval}).
The advantage of a trajectory is its reward minus the mean reward of its group, divided by the standard deviation of these rewards.
Groups whose rewards are all equal therefore have zero advantage and contribute no gradient.
Following DAPO~\cite{yu2025dapo}, we clip the probability ratio to $[0.8, 1.28]$ and average the loss over all tokens of an update.
Trajectories truncated by the round or token limits are excluded from the loss.
We add no KL penalty.
We train LoRA adapters~\cite{hu2022lora} with rank 64 and $\alpha=128$ on the attention and feed-forward projections of the BAGEL expert that generates text, and all other weights stay frozen.
We use Adam without weight decay and a constant learning rate of $10^{-5}$.

A tool call pauses decoding until the tool returns its image, and an image step is drawn by the frozen generation expert with the settings of the evaluation.
Either image is appended to the context and acts as an observation of the environment.
For the update, each trajectory is replayed with all its images as context, and the objective covers only the sampled text tokens, including tool calls.
A trajectory whose context would exceed 40{,}960 tokens is stopped and left out of the loss.

The training data for reinforcement learning contain 12{,}178 questions: 2{,}819 on Depth, 3{,}147 on Frozen Lake, 3{,}121 on Visual Search and 3{,}091 on Jigsaw.
Of these, 1{,}739 come from the question pool of \miha-SFT but were held out from its training; the other 10{,}439 are new.
No two of these questions share an input image.
No newly generated Frozen Lake map equals a test map under any rotation or flip.
On the other tasks, we remove new questions whose images nearly duplicate a test image of VStar, HardBLINK or VisPuzzle.

\Cref{tab:supp_rl_forced} gives the forced-route scores behind \cref{fig:rl_forced}.

\begin{table}[h]
\centering
\footnotesize
\setlength{\tabcolsep}{5pt}
\begin{tabular}{@{}lcccccc@{}}
\toprule
 & \multicolumn{3}{c}{Forced \texttt{tool}} & \multicolumn{3}{c}{Forced \texttt{image\_editing}} \\
\cmidrule(lr){2-4}\cmidrule(l){5-7}
Benchmark & SFT & RL & $\Delta$ & SFT & RL & $\Delta$ \\
\midrule
VSP & 54.3 & 61.7 & $+$7.4 & 55.3 & 55.5 & $+$0.2 \\
VStar & 67.0 & 71.7 & $+$4.7 & 64.9 & 68.6 & $+$3.7 \\
HardBLINK & 65.1 & 71.2 & $+$6.1 & 59.9 & 62.1 & $+$2.2 \\
VisPuzzle & 95.3 & 95.5 & $+$0.2 & 76.0 & 56.3 & $-$19.7 \\
BLINK-J$^\star$ & 54.7 & 52.7 & $-$2.0 & 63.3 & 57.3 & $-$6.0 \\
\bottomrule
\end{tabular}
\caption{Forced-route pass@1 (\%) of \miha-SFT and \miha-RL, the scores behind \cref{fig:rl_forced}. $\Delta$ is the score of \miha-RL minus that of \miha-SFT. $^\star$Out of distribution.}
\label{tab:supp_rl_forced}
\end{table}

\subsection{Evaluation}
\label{sec:supp_eval}
The test benchmarks have 600 questions (VSP, navigation part), 191 (VStar), 372 (HardBLINK), 400 (VisPuzzle) and 150 (BLINK-J).
Published results in \cref{tab:external} are taken from ThinkMorph~\cite{gu2025thinkmorph}, AdaReasoner~\cite{song2026adareasoner} (also for DeepEyes~\cite{zheng2025deepeyes} and Pixel-Reasoner~\cite{wang2025pixelreasoner} on VSP and BLINK-J), Visual-OPSD~\cite{li2026visualopsd} and CounterCredit~\cite{peng2026countercredit} (for DeepEyes, Pixel-Reasoner and Mini-o3~\cite{lai2025minio3} on VStar); GPT-5~\cite{openai2026gpt5}, Gemini 2.5 Flash~\cite{gemini2025gemini25} and Qwen2.5-VL~\cite{bai2025qwen25vl} answer directly.
Visual-OPSD is initialized from ThinkMorph-7B and distilled into text-only reasoning; it has not released its weights, so its HardBLINK score and average are missing.
For the published models in \cref{tab:external}, VSP scores taken from AdaReasoner are its navigation scores.
We measured ourselves the HardBLINK scores of all published models except Visual-OPSD, the VisPuzzle scores of the four tool-use models, and the VSP and BLINK-J scores of Mini-o3, on the questions used for \miha.
Each model follows its released inference protocol (prompt, tool interface and answer format).
Decoding is greedy, except for BAGEL-7B (temperature 1) and ThinkMorph-7B (temperature 0.3, as in its evaluation code).
An answer is correct if it names the gold option by its letter or its text.
AdaReasoner-7B (its Randomized release) is given the tool our models use on each benchmark, EstimateDepth on HardBLINK and RearrangeTiles on VisPuzzle.

Our models take up to 12 tool rounds.
Frozen Lake paths are scored with the rule of ThinkMorph~\cite{gu2025thinkmorph}, under which a path fails if it enters a hole and must end on the goal.
We sample our models at temperature 1 and report pass@1, the score of the first sample.
On VStar, single-sample scores vary widely, so pass@1 is the mean over eight samples.
pass@$k$ is the share of questions answered correctly by at least one of the first $k$ samples.
Under route-forced decoding, we sample the model again on each question until a trajectory takes the given route, as identified from its special tokens, with no limit on the number of draws.
For a route that the model almost never takes on a benchmark, we also mask the special tokens that open the other routes.
Under this decoding, a switching trajectory counts as the route it starts with.
One that switches from \texttt{tool} to \texttt{image\_editing} counts as \texttt{tool}, and the reverse counts as \texttt{image\_editing}.

\subsection{A Larger Training-Free Agent}
\label{sec:supp_agents}
The gray rows of \cref{tab:external} report the training-free agent of \cref{sec:exp_joint} with a larger reasoner, Qwen3.8-27B, with and without the editor; all agents are scored by strict accuracy on the 1{,}713 test questions.
For each task, a handcrafted strategy requires the first action to be an edit toward the target of our \texttt{image\_editing} route: a path on the map, a box around the queried object, a depth map that keeps the marked points, or the assembled image.
After each edit, the agent checks whether the image follows its instruction.
With Qwen3.8-27B, it reports a failed edit on 74\% of the questions on VSP and HardBLINK and on 73\% on VisPuzzle, against 14\% on VStar and 27\% on BLINK-J.
With BAGEL-7B as both reasoner and editor, the agent even scores below BAGEL-7B answering directly on VStar, VisPuzzle and BLINK-J.
Without the editor (tools only), the Qwen3.8-27B agent scores higher on every benchmark, so its scores come from the larger reasoner and the deterministic tools, not from the edited images.

\section{Additional Analyses}
\label{sec:supp_analysis}

\subsection{Route Use}
\label{sec:supp_routes}

\begin{figure}[t]
\centering
\includegraphics[width=\linewidth]{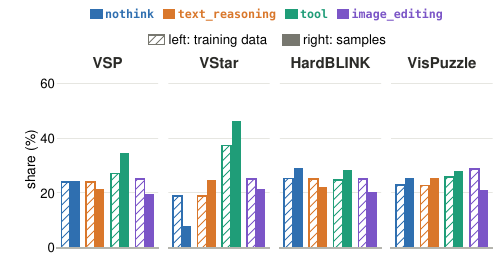}
\caption{Route shares of the multi-route model. In each pair, the hatched bar (left) is the share in the training data of the task and the solid bar (right) the share among the model's first samples. A trajectory counts as the route it starts with. BLINK-J is out of distribution and not shown; its shares are in \cref{tab:single}.}
\label{fig:route_share}
\end{figure}

\paragraph{All four routes stay in use.}
\Cref{tab:single} gives the route shares of the multi-route model; \cref{fig:route_share} sets them beside the shares in its training data.

\paragraph{Route use is close to the training mix on VSP, HardBLINK and VisPuzzle.}
On VSP, HardBLINK and VisPuzzle, the route shares stay within 8 percentage points of those in the training data.
On VStar, in contrast, they depart from the training data and lean toward \texttt{tool} (46.1\% \vs 37.3\%).

\paragraph{Route shares on Frozen Lake.}
In the Frozen Lake training data, the AdaReasoner navigation questions are the main source of $8{\times}8$ navigation maps.
These questions carry about twice as many \texttt{tool} and switch trajectories as trajectories of each other route.

\subsection{Complementary Routes}
\label{sec:supp_compl}
\Cref{tab:overlap} shows that forced \texttt{tool} and forced \texttt{image\_editing} solve different questions, and \cref{fig:route_gap} extends the comparison to all four forced routes. \Cref{tab:supp_overlap,tab:supp_route_gap} give the numbers behind both figures. Here we turn to repeated samples.

\begin{table}[h]
\centering
\footnotesize
\setlength{\tabcolsep}{5pt}
\begin{tabular}{@{}lcccc@{}}
\toprule
Benchmark & \shortstack{\texttt{tool}\\only} & both & \shortstack{\texttt{image\_editing}\\only} & neither \\
\midrule
VSP & 9.7 & 57.7 & 17.0 & 15.7 \\
VStar & 16.8 & 59.7 & 6.8 & 16.8 \\
HardBLINK & 16.1 & 62.4 & 9.9 & 11.6 \\
VisPuzzle & 30.3 & 64.0 & 1.8 & 4.0 \\
BLINK-J$^\star$ & 16.7 & 29.3 & 30.7 & 23.3 \\
\bottomrule
\end{tabular}
\caption{Share of questions (\%) that forced \texttt{tool} and forced \texttt{image\_editing} answer correctly, the numbers behind \cref{tab:overlap}. The multi-route model answers each question once per route. $^\star$Out of distribution.}
\label{tab:supp_overlap}
\end{table}

\begin{table}[h]
\centering
\footnotesize
\setlength{\tabcolsep}{3.5pt}
\begin{tabular}{@{}lcccc@{}}
\toprule
Benchmark & \shortstack{own\\choice} & \shortstack{best fixed\\route} & \shortstack{best route\\per question} & $\Delta$ \\
\midrule
VSP & 73.2 & 74.7 {\scriptsize(\texttt{image\_editing})} & 87.0 & $+$13.8 \\
VStar & 70.6 & 76.4 {\scriptsize(\texttt{tool})} & 88.0 & $+$17.4 \\
HardBLINK & 74.2 & 78.5 {\scriptsize(\texttt{tool})} & 92.2 & $+$18.0 \\
VisPuzzle & 79.0 & 94.3 {\scriptsize(\texttt{tool})} & 98.3 & $+$19.3 \\
BLINK-J$^\star$ & 70.7 & 78.0 {\scriptsize(\texttt{nothink})} & 92.0 & $+$21.3 \\
\bottomrule
\end{tabular}
\caption{Own choice, best fixed route and best route per question of the single-task multi-route models, the numbers behind \cref{fig:route_gap}. Own choice is pass@1 when the models choose the route themselves. Each forced route is sampled once per question, and the route in parentheses is the best fixed route. $\Delta$ is the best route per question minus own choice. $^\star$Out of distribution.}
\label{tab:supp_route_gap}
\end{table}

\paragraph{Questions solved by another route.}
On HardBLINK, all eight samples of the single-route \texttt{tool} model are wrong on 47 questions; the multi-route model solves 38 of them, and for 20 of these its first correct sample uses \texttt{image\_editing}.
Conversely, it solves 16 of the 19 questions that the \texttt{image\_editing} model never solves, and for 10 of these its first correct sample uses \texttt{tool}.

\paragraph{Repeated samples take different routes and solve more questions.}
Because the question does not fix the route, repeated samples of one question often take different routes: on VStar, the eight samples of 189 of the 191 questions use at least two routes.
When one route fails on a question, another may still answer it: from pass@1 to pass@8 (\cref{tab:supp_pass8}), the multi-route model gains 19.5--26.6 points and has the highest pass@8 on VSP and HardBLINK.

\begin{table}[t]
\centering
\footnotesize
\setlength{\tabcolsep}{2.8pt}
\begin{tabular}{@{}lccccc@{}}
\toprule
Model & VSP & VStar & HardBLINK & VisPuzzle & BLINK-J$^\star$ \\
\midrule
\texttt{nothink} & 80.3 & 85.9 & 58.9 & 89.3 & 78.0 \\
\texttt{text\_reasoning} & 83.7 & 88.5 & 78.5 & 95.0 & 95.3 \\
\texttt{tool} & 89.7 & \textbf{94.8} & 87.4 & \textbf{99.8} & \textbf{100.0} \\
\texttt{image\_editing} & \underline{90.2} & 89.0 & \underline{94.9} & 95.8 & 90.7 \\
\midrule
Multi-route (ours) & \textbf{93.7} & \underline{94.2} & \textbf{97.0} & \underline{98.5} & \underline{97.3} \\
\bottomrule
\end{tabular}
\caption{pass@8 (\%) of the single-task models of \cref{tab:single}, from separate runs (see pass@$k$ below). \textbf{Best}, \underline{second}. $^\star$Out of distribution.}
\label{tab:supp_pass8}
\end{table}

\begin{figure*}[t]
\centering
\includegraphics[width=\linewidth]{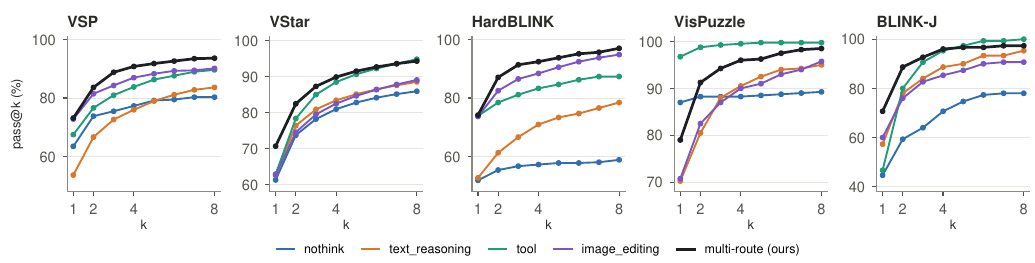}
\caption{pass@$k$ (\%) of the single-route models and the multi-route model of \cref{tab:single}, for $k=1,\ldots,8$.}
\label{fig:passk}
\end{figure*}

\paragraph{pass@$k$.}
\label{sec:supp_passk}
\Cref{fig:passk} shows pass@$k$ for $k=1,\ldots,8$ for the models of \cref{tab:single}.
The curves come from runs that draw up to eight samples per question and stop at the first correct one, so that pass@$k$ is the share of questions solved within the first $k$ samples.
For \texttt{nothink} on VSP, the curve starts at the pass@1 of \cref{tab:single}, and its later points come from a separate training run.
\Cref{tab:supp_pass8} gives the last point of each curve.
On VStar, VisPuzzle and BLINK-J, the \texttt{tool} model is higher than the multi-route model at pass@8, by 0.6, 1.3 and 2.7 points. On VisPuzzle, the \texttt{tool} model renders every candidate arrangement (\cref{sec:exp_routes}), which solves 399 of the 400 questions within eight samples.

\subsection{Switching}
\label{sec:supp_switch_analysis}
This section gives the criteria and counts behind \cref{sec:exp_switch}, examines when and how the model switches, and reports an ablation on the share of switching trajectories.

\paragraph{Right and wrong first steps.}
On VSP, a first path is right if it ends on the goal without entering a hole or leaving the map.
On VisPuzzle, a first RearrangeTiles call is right if its order is the correct arrangement.
On VStar, we count a first crop as right if it covers at least 80\% of every target box annotated in VStar and every target box fills at least 1\% of the crop, and as wrong otherwise.

\paragraph{Switching on VSP and VStar.}
Forced onto \texttt{tool} on VSP, the multi-route model scores 67.3.
On VStar, switching usually goes from cropping to \texttt{image\_editing}.
The model switches to \texttt{image\_editing} in 43.8\% of the samples whose first crop is wrong and in 13.0\% of those whose first crop is right.
On the 170 questions where both models have a wrong first crop, the samples of the multi-route model that start with one end correctly in 68.1\% of cases, against 56.8\% for the single-route \texttt{tool} model.
After a wrong first path on VSP, 68.0\% of the samples that switch end correctly, against 38.5\% of those that stay.
On VSP, the gain of switching is largest on the hardest maps: on $8{\times}8$, 15 of the 24 switched samples are correct, against 5 for the single-route \texttt{tool} model.

\begin{table}[h]
\centering
\footnotesize
\setlength{\tabcolsep}{2.5pt}
\begin{tabular}{@{}llrrrr@{}}
\toprule
 & First step & Samples & Switch (\%) & Acc.\ switched & Acc.\ stayed \\
\midrule
VSP & wrong path & 138 & 90.6 & 68.0 & 38.5 \\
    & right path & 69 & 4.3 & 66.7 & 100.0 \\
\midrule
VStar & wrong crop & 525 & 43.8 & 57.8 & 76.3 \\
   & right crop & 169 & 13.0 & 86.4 & 92.5 \\
\bottomrule
\end{tabular}
\caption{The multi-route model switches mainly after a wrong first visual step. Its samples are split by whether their first visual step was right. Samples is the number of such samples, pooled over the eight samples per question on VStar, and Switch is the share of them that switch to the other visual route. Acc.\ is the share (\%) of the switched or stayed samples that end with the correct answer.}
\label{tab:supp_switch_counts}
\end{table}

\begin{figure*}[t]
\centering
\includegraphics[width=\linewidth]{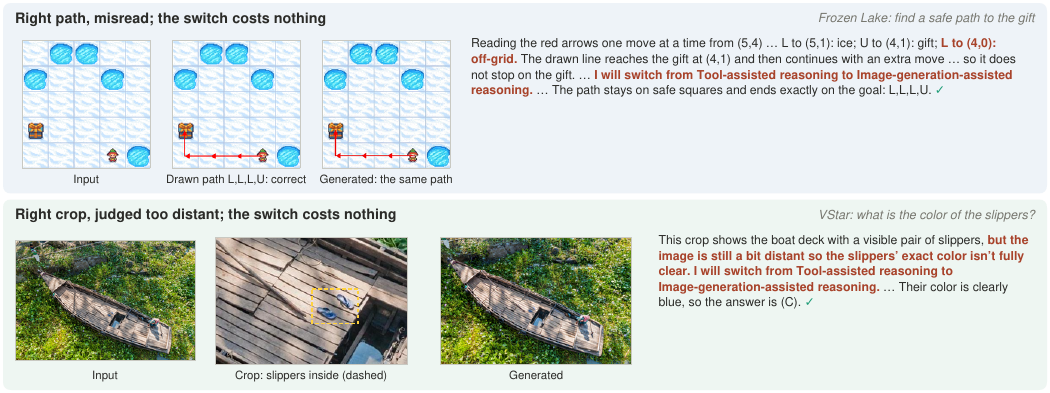}
\caption{Switching after a correct first visual step. Top: on VSP, the drawn path is correct, but the model reads an extra move past the goal, switches, and generates the same path. Bottom: on VStar, the crop shows the slippers (dashed box), but the model judges them too distant, switches, and still answers correctly.}
\label{fig:supp_false_switch}
\end{figure*}

\paragraph{Switching after a correct first step.}
On VSP, the model switches after a correct path in only 3 of 69 samples.
In two of them, it misreads its own drawing: it reports a move past the goal that the drawn path does not contain, switches to \texttt{image\_editing} and ends correctly (\cref{fig:supp_false_switch}, top).
In the third, the path reaches the goal, leaves it and returns to it; the model rejects the path, judging that it does not stop on the goal, and its final answer is wrong.
On VStar, the model switches after 22 of the 169 right crops, and 19 of these samples still end correctly.
In \cref{fig:supp_false_switch} (bottom), the crop shows the slippers, yet the model judges them too distant, switches, and still answers correctly.

\paragraph{Failures that training never shows.}
In training, a switch on Frozen Lake follows a path that enters a hole, stops short of the goal or passes it (\cref{sec:supp_switch}).
On VSP, 122 of the 138 wrong first paths are of these kinds, and the model switches after 110 of them (90.2\%).
Of the remaining 16 paths, 15 leave the map, which no training path does.
The model switches after 14 of them, and 11 of these samples end with the correct answer.
In 12 of the 15, the path passes the goal before it leaves the map, and the model applies the check it learned in training, that a path must stop on the goal, to reject it.
\Cref{sec:supp_cs_offmap} shows two of these samples in full.
In the first, the model reads the last move as off the grid; in the second, it reads the square beyond the edge as ice.

\paragraph{Switching on Depth and Jigsaw.}
Although switching is useful on Frozen Lake and Visual Search, Depth and Jigsaw provide limited scope for it.
On Depth, situations that call for a switch rarely arise, so we do not construct switching trajectories for it.
On Jigsaw, switching competes with the \texttt{tool} route, which itself proceeds by trial and error: the model assembles one candidate arrangement after another, so a wrong arrangement leads to the next candidate rather than to a switch.
As a result, the model switches in only 5.3\% of its VisPuzzle samples.

\begin{table*}[t]
\centering
\footnotesize
\setlength{\tabcolsep}{5pt}
\begin{tabular}{@{}lcccccccc@{}}
\toprule
 & Training & \multicolumn{7}{c}{Test} \\
\cmidrule(lr){2-2}\cmidrule(l){3-9}
 & & & & & \multicolumn{2}{c}{Switch after first call (\%)} & \multicolumn{2}{c}{Accuracy after first call (\%)} \\
\cmidrule(lr){6-7}\cmidrule(l){8-9}
Benchmark & \shortstack{budget\\used (\%)} & \shortstack{switched\\samples (\%)} & pass@1 & pass@8 & wrong & right & wrong & right \\
\midrule
VSP & 0 & 0.0 & 68.5 & 91.5 & 0.0 & 0.0 & 44.7 & 98.9 \\
 & 50 & 16.0 & 71.7 & 93.2 & 66.9 & 8.1 & 60.3 & 96.8 \\
 & 100 & 21.3 & 73.2 & 93.7 & 90.6 & 4.3 & 65.2 & 98.6 \\
\midrule
VStar & 0 & 0.0 & 65.4 & 94.2 & 0.0 & 0.0 & 69.2 & 80.0 \\
 & 50 & 14.1 & 70.2 & 94.8 & 43.5 & 0.0 & 69.4 & 94.4 \\
 & 100 & 17.3 & 70.6 & 94.2 & 43.8 & 13.0 & 68.2 & 91.7 \\
\midrule
VisPuzzle & 0 & 0.0 & 78.0 & 99.3 & 0.0 & 0.0 & 95.3 & 97.6 \\
 & 50 & 3.0 & 81.0 & 99.3 & 4.4 & 2.1 & 95.6 & 91.7 \\
 & 100 & 5.3 & 79.0 & 98.5 & 5.5 & 2.6 & 94.5 & 92.3 \\
\bottomrule
\end{tabular}
\caption{Switching data teach the model when to switch. On VSP, they raise the accuracy after a wrong first path from 44.7\% with no switching data to 65.2\% with the full budget. The full budget is all switching trajectories that our construction rules yield for a task, 3.6\%, 4.2\% and 8.8\% of the training trajectories of Frozen Lake, Visual Search and Jigsaw. Budget used is the share of this budget in the training data, and the 100\% model is the multi-route model of \cref{tab:single}. All other columns are measured on the test sets. Switched samples is the share of test samples that switch routes. The pass@8 column gives the share of questions that at least one of eight samples answers correctly. The last four columns use only the test samples whose first step is a tool call, split by whether that call is right (criteria in \cref{sec:supp_switch_analysis}).}
\label{tab:supp_switch_ratio}
\end{table*}

\paragraph{A generated zoomed view.}
The zoomed views of \cref{sec:exp_switch} combine the two routes within one image. No training trajectory does this.
In \cref{fig:switch} (bottom right), the crop misses most of the tissue box; the generated view shows the region near the windshield, and from this view the model reads the color of the tissue box correctly.

\paragraph{Ablation on the switching data ratio.}
\label{sec:supp_switch_ratio}
\Cref{sec:exp_switch} shows that a small share of switching trajectories suffices for the model to learn switching. Here we examine what these trajectories contribute by removing half or all of them. This ablation uses the multi-route models of Frozen Lake, Visual Search and Jigsaw, the three tasks that have such trajectories. The full switching budget of a task consists of all switching trajectories that the construction rules of \cref{sec:supp_switch} yield for it. For each task, we train the multi-route model with 0\%, 50\% and 100\% of this budget and call the resulting models the 0\%, 50\% and 100\% models (\cref{tab:supp_switch_ratio}). All other training trajectories stay the same. We compare the three models in how often they switch, in their accuracy after a wrong first step, and in their pass@1.
The models start from BAGEL-7B-MoT and use AdamW with a cosine schedule and the trajectory packing of \cref{sec:supp_train}.
The 50\% model uses half of the switching trajectories, drawn at random.
We evaluate the three models of each task on the test sets of \cref{tab:single}.

With more switching trajectories, the model switches more often, and still mainly after a wrong first step. The 0\% models never switch, and the share of test samples that switch grows with the budget on VSP, VStar and VisPuzzle. Among the VSP test samples whose first path is wrong, the 50\% model switches in 66.9\% and the 100\% model in 90.6\%. After a right first step, no model switches in more than 13.0\% of the samples on any benchmark.

On VSP, the accuracy after a wrong first path rises from 44.7\% for the 0\% model to 60.3\% for the 50\% model and 65.2\% for the 100\% model. On VStar and VisPuzzle, this accuracy differs by at most 1.2 points between the three models. As observed in \cref{sec:exp_switch} for VisPuzzle, a wrong first step on these two benchmarks can be recovered without switching. Even the 0\% models answer correctly after 69.2\% of the wrong first steps on VStar and 95.3\% on VisPuzzle.

The 0\% models also have the lowest pass@1 on every benchmark, 1.0 (VisPuzzle) to 5.2 (VStar) points below the 100\% models. The 50\% models are at most 1.5 points below the 100\% models. Half of the budget therefore already gives most of the gain.

Switching trajectories thus teach the model when to switch. They raise the accuracy after a wrong first visual step on VSP, where such a step is hard to recover from without switching.

\section{Extended Related Work}
\label{sec:supp_related}

This section extends \cref{sec:related}.

\subsection{Visual Tool Use and Visual Imagination}
\label{sec:supp_related_routes}

Many visual questions become easier after an intermediate step that makes the relevant information easier to inspect or manipulate, and recent work lets multimodal models take such steps in two ways~\cite{su2025thinking}.
With \emph{visual tool use}, the model calls external programs and reasons over the images they return.
Early systems compose off-the-shelf vision models through programs or prompts written by a language model, without training~\cite{gupta2022visual,wu2023visual}, and Visual Sketchpad~\cite{hu2024visualsketchpad} gives models drawing and annotation tools.
Visual CoT~\cite{shao2024visual} trains models to mark the key region with a bounding box and answer from that region, while DeepEyes~\cite{zheng2025deepeyes}, Pixel Reasoner~\cite{wang2025pixelreasoner} and Adaptive-CoF~\cite{zhang2025adaptive} train models to inspect visual evidence actively through operations such as cropping and zooming.
OpenThinkIMG~\cite{su2025openthinkimg} and Visual-ARFT~\cite{liu2025visual} learn tool use with reinforcement learning, Mini-o3~\cite{lai2025minio3} extends it to long, multi-turn visual search, and AdaReasoner~\cite{song2026adareasoner} studies how to coordinate several tools during iterative reasoning.
A more general line uses code as the tool.
CodeVQA~\cite{subramanian2023modular} answers visual questions by generating Python programs that compose pretrained vision models, HYDRA~\cite{ke2024hydra} adds a controller between an LLM planner and reasoner, VADAR~\cite{marsili2025visual} lets LLM agents extend a Pythonic API with new functions for 3D spatial reasoning, and VPD~\cite{hu2023visual} distills sampled and verified programs into a single vision-language model.
PyVision~\cite{zhao2025pyvision} lets a model generate, execute and refine Python tools for the task at hand without training, while VTool-R1~\cite{wu2025vtoolr1}, Visual-ARFT~\cite{liu2025visual}, CodeVision~\cite{guo2025thinking}, CodeV~\cite{hou2025codev} and DeepEyesV2~\cite{hong2025deepeyesv2} train models, mainly with reinforcement learning, to call Python image operations or write image-processing code; DeepEyesV2 also executes code alongside web search, and CodeV rewards the tool inputs and outputs directly.
CodePlot-CoT~\cite{duan2025codeplotcot} applies the same idea to mathematics, rendering plotting code into images that serve as visual thoughts.
In our formulation, code is another interface for the \texttt{tool} route (\cref{sec:routes}); \miha uses a fixed set of task tools (\cref{tab:data}), and the shared-question construction of \cref{sec:data} applies in principle to code tools as well.
With \emph{visual imagination}, a unified model generates the intermediate image itself.
MVoT~\cite{li2025mvot} visualizes intermediate reasoning states, Thinking with Generated Images~\cite{chern2025thinking} lets a model generate visual subgoals and critique its own visual hypotheses, and ThinkMorph~\cite{gu2025thinkmorph} trains interleaved text--image reasoning in which generated images become context for later steps.
Zebra-CoT~\cite{li2025zebracot} and MathCanvas~\cite{shi2025mathcanvas} provide interleaved text--image reasoning data across many domains and for mathematics, respectively.
Whiteboard-of-Thought~\cite{menon2024whiteboardofthought} lies between the two lines: the model writes drawing code and reasons over the rendered image.
Other work imagines in latent space instead of in pixels, through latent visual tokens or visual embeddings~\cite{yang2025machine,zhang2025latent,zhang2025deepsketcher}; \miha generates pixel-level images, in the same form as the images that its tools return.
In both lines, a model is trained on one of the two and cannot turn to the other.
\miha learns both in one set of weights, on the same questions, and can turn to one when the other fails.

\subsection{Multi-Route Visual Reasoning}
\label{sec:supp_related_multi}

Another line of work lets a model vary its reasoning process with the question.
TON~\cite{wang2025ton} and R-4B~\cite{jiang2025r4b} train multimodal models to decide when explicit reasoning is useful and when a direct answer suffices.
AVR~\cite{huang2026avr} extends this choice to different levels of visual reasoning, and AdaTooler-V~\cite{wang2025adatoolerv} learns when a visual tool call is worth making.
AdaVaR~\cite{li2026movt} learns textual and visually grounded reasoning modes during supervised training and improves the choice between them with reinforcement learning.
\miha shares the premise of these methods that one model should have more than one way to approach a visual question, and extends the set of routes to include both visual imagination and visual tool use.

Closest to our setting is work that combines external tools with native image generation in one model.
ToolArtist~\cite{zhao2026toolartist} does so for agentic image synthesis, where the generated image is the final output rather than a step of reasoning toward an answer.
ReImaGin~\cite{singhi2026reimagin} instead lets a training-free agent call an image generator or editor together with programmatic utilities; we compare \miha with agents of this kind in \cref{sec:exp_joint} and \cref{sec:supp_agents}.
To our knowledge, no prior model learns visual imagination and visual tool use as alternative routes for the same visual questions, or switches from one to the other within a trajectory when the first fails.
\miha learns both, together with direct answering and text reasoning, through supervised fine-tuning on routes built for shared questions and a small share of failure-driven switching trajectories.

\section{Qualitative Examples}
\label{sec:supp_cases}
\begin{figure*}[t]
\centering
\includegraphics[width=\linewidth,trim={0 0 0 15pt},clip]{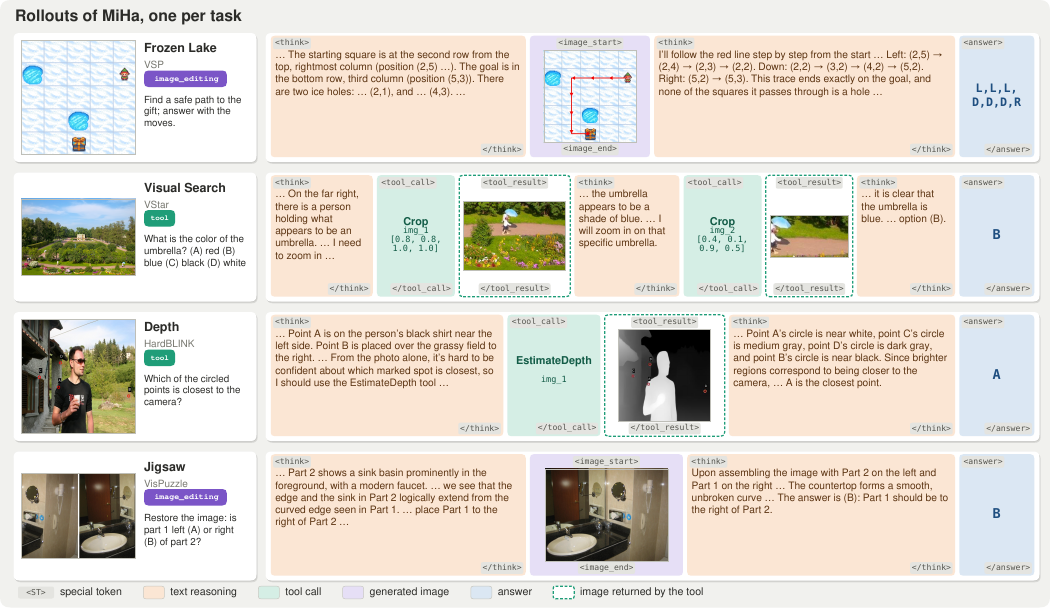}
\caption{Rollouts of \miha-SFT, one per task.}
\label{fig:cases}
\end{figure*}

\Cref{fig:cases} shows one rollout of \miha-SFT on each task.
Each is the first sample on its question, and all four are correct.
On Frozen Lake and Jigsaw it takes \texttt{image\_editing}: it draws the path on the map, or assembles the two parts in the order it has chosen, and then checks the generated image.
On Visual Search and Depth it takes \texttt{tool}: it crops twice, the second time on the returned crop, to read the color of a small umbrella, and it reads the depth map returned by EstimateDepth to rank the marked points.

\clearpage
\onecolumn
\raggedbottom
\begingroup
\definecolor{cardbg}{HTML}{FBF6EC}
\definecolor{cardhead}{HTML}{F3E7D1}
\definecolor{cardline}{HTML}{E6D8BD}
\newcommand{\csbox}[2]{\par\nointerlineskip\noindent{\setlength{\fboxsep}{0pt}\colorbox{#1}{\begin{minipage}{\linewidth}\leftskip=0pt\hbox to\linewidth{\hfil\begin{minipage}{\dimexpr\linewidth-14pt\relax}#2\end{minipage}\hfil}\end{minipage}}}\par\nointerlineskip}
\newcommand{\csimgs}[3]{\tikz[baseline=(i.north)]{\node[inner sep=0pt] (i) {#2};\draw[#1, line width=0.9pt] (i.south west) rectangle (i.north east);\node[anchor=north west, inner xsep=2pt, inner ysep=1.2pt, fill=#1, text=white, font=\sffamily\bfseries\fontsize{6}{7}\selectfont] at (i.north west) {#3};}}%
\newcommand{\cscall}[2]{{\setlength{\fboxsep}{1.2pt}\colorbox{handc!12}{\ttfamily\fontsize{7}{8.5}\selectfont\color{handc!70!black}\textbf{#1}(#2)}}}
\newcommand{\csans}[1]{{\setlength{\fboxsep}{1.2pt}\colorbox{ansc!15}{\sffamily\fontsize{7}{8.5}\selectfont\color{ansc}\textbf{Answer: #1}}}}
\newcommand{\csgen}{{\sffamily\fontsize{7}{8.5}\selectfont\color{mindc}\textbf{[generates an image]}}}
\newcommand{\csgt}[2]{\csbox{cardbg}{\vspace{4pt}{\sffamily\fontsize{7.5}{9}\selectfont Ground truth: \textbf{#1}\quad \ifnum\pdfstrcmp{#2}{correct}=0 {\color{goodc}\textbf{correct}}\else{\color{badc}\textbf{wrong}}\fi}\vspace{5pt}}}
\newcommand{\csnote}[1]{\csbox{cardbg}{\vspace{4pt}{\itshape\fontsize{9}{10.8}\selectfont #1\par}\vspace{1pt}}\nobreak}
\newcommand{\csrow}[2]{\csbox{cardbg}{\vspace{3pt}\noindent\begin{minipage}[t]{0.70\linewidth}\fontsize{7.6}{9.6}\selectfont\raggedright #1\end{minipage}\hfill\begin{minipage}[t]{0.27\linewidth}\vspace{1pt}\centering #2\end{minipage}\par\vspace{3pt}{\color{cardline}\hrule height 0.5pt}}}
\newenvironment{cscard}[1]{\par\ifdim\dimexpr\pagegoal-\pagetotal\relax<5cm\newpage\fi\medskip\csbox{cardhead}{\vspace{4pt}{\sffamily\bfseries\normalsize #1\par}\vspace{4pt}}\nobreak}{\par\bigskip}

\newcommand{\csimg}[3]{\tikz[baseline=(i.center)]{\node[inner sep=0pt] (i) {#2};\draw[#1, line width=1pt] (i.south west) rectangle (i.north east);\node[anchor=north west, inner xsep=2pt, inner ysep=1.2pt, fill=#1, text=white, font=\sffamily\bfseries\fontsize{6}{7}\selectfont] at (i.north west) {#3};}}
\section{Case Study}
\label{sec:supp_case_study}
This section shows trajectories in three groups: trajectories from our training data (\cref{sec:supp_cs_train}), trajectories of \miha-SFT and of the multi-route models on the test benchmarks (\cref{sec:supp_cs_test}), and the same questions answered before and after reinforcement learning (\cref{sec:supp_cs_rl}).
Each card shows one trajectory: the question with its input image, then the steps of the trajectory in order, each with the image it produces on the right (a tool result in green, a generated image in purple). The text of the steps is verbatim; we drop the special tokens and the system prompt, show each tool call by its name and arguments, and omit the JSON of tool results.

\subsection{Training Trajectories}
\label{sec:supp_cs_train}
Each training trajectory is a sequence of segments.
Text, including tool calls, is trained with the cross-entropy loss and a generated image with the image loss; input images, tool results and wrong intermediate images serve only as context.
For each task, we show one question with two trajectories, one on the \texttt{tool} route and one on the \texttt{image\_editing} route, or a switching trajectory for Frozen Lake.
The two Depth trajectories come from the data of the single-task Depth models.

\begin{cscard}{Frozen Lake, \texttt{tool} route}
\csnote{The first drawn path enters a hole. The trajectory reads the drawing move by move, rejects the route and draws a second path that reaches the goal.}
\csrow{\textbf{Question.} You are a maze solver. Your goal is to guide a player from the start to the goal on a grid map while avoiding holes, using the fewest moves. The player can move one square at a time in the directions left (L), right (R), up (U), or down (D). Moving off the edge has no effect, and falling into a hole results in failure. Reaching the goal means success. Answer with the move sequence, for example L,R,U,D.\newline \newline Please generate action plan for the input maze image.}{\csimgs{inpc}{\includegraphics[width=0.95\linewidth,height=3.0cm,keepaspectratio]{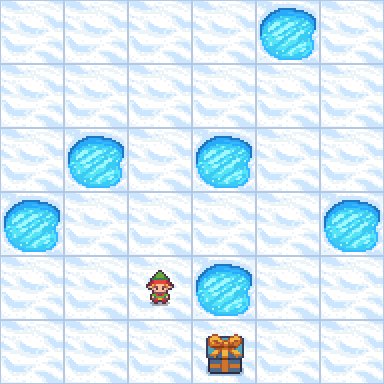}}{Input}}
\csrow{I will locate the elf so I can start the path at the player's actual square. \cscall{Point}{description=Elf}}{\csimgs{handc}{\includegraphics[width=0.95\linewidth,height=3.0cm,keepaspectratio]{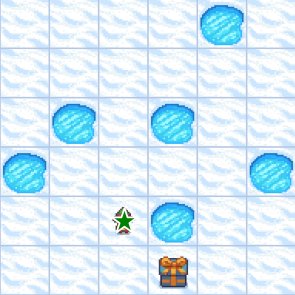}}{Tool result}}
\csrow{The elf is at row 5, column 3, pixel (160, 288). I will locate the gift next. \cscall{Point}{description=Gift}}{\csimgs{handc}{\includegraphics[width=0.95\linewidth,height=3.0cm,keepaspectratio]{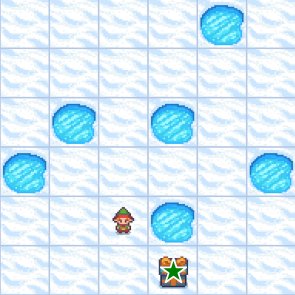}}{Tool result}}
\csrow{The gift is at row 6, column 4, pixel (224, 352). I will locate the ice holes to check which squares the path must avoid. \cscall{Point}{description=Ice Holes}}{\csimgs{handc}{\includegraphics[width=0.95\linewidth,height=3.0cm,keepaspectratio]{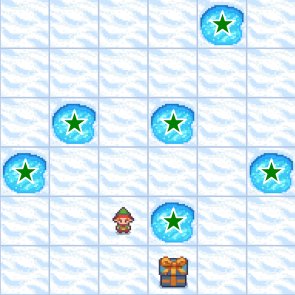}}{Tool result}}
\csrow{I used Point to locate the elf start, the gift goal, and all ice holes, then summarized them into the grid map shown. I interpret squares as (row, column) with the top-left corner as (1,1).\newline \textasciigrave\textasciigrave\textasciigrave{}\newline FFFFHF\newline FFFFFF\newline FHFHFF\newline HFFFFH\newline FFSHFF\newline FFFGFF\newline \textasciigrave\textasciigrave\textasciigrave{}\newline From the elf at (5,3), I will move toward the gift at (6,4) using the most direct route based on their Manhattan distance. The idea is to go one step right and then one step down to arrive at the goal.\newline - Right: (5,3) -\textgreater{} (5,4)\newline - Down: (5,4) -\textgreater{} (6,4)\newline This path should take 2 moves and reach the gift exactly, matching the Manhattan distance between start and goal. I expect both steps to stay on safe ice and finish at the gift. \cscall{Draw2DPath}{start\_point=[160.0, 288.0], directions=R,D, pixel\_coordinate=True}}{\csimgs{handc}{\includegraphics[width=0.95\linewidth,height=3.0cm,keepaspectratio]{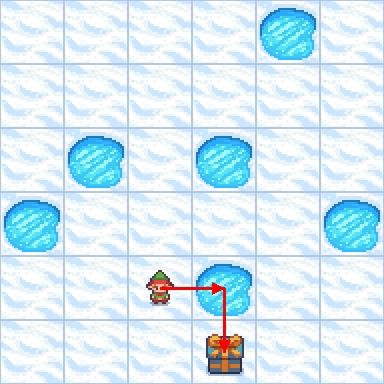}}{Tool result}}
\csrow{Now I read the drawing move by move, starting at the elf at (5,3), and check each square the arrows reach.\newline - R to (5,4): hole\newline The first move lands on a hole at (5,4), so this route fails immediately. I need to avoid that square and choose a different 2-move path.\newline I will instead step down first to get onto safe ice and then step right to reach the gift. This keeps the route direct while avoiding the hole.\newline - Down: (5,3) -\textgreater{} (6,3)\newline - Right: (6,3) -\textgreater{} (6,4)\newline Going down to (6,3) and then right to (6,4) stays off all holes and ends exactly on the gift. It is also shortest because it uses 2 moves, which equals the Manhattan distance, so no 1-move solution can exist. \cscall{Draw2DPath}{start\_point=[160.0, 288.0], directions=D,R, pixel\_coordinate=True}}{\csimgs{handc}{\includegraphics[width=0.95\linewidth,height=3.0cm,keepaspectratio]{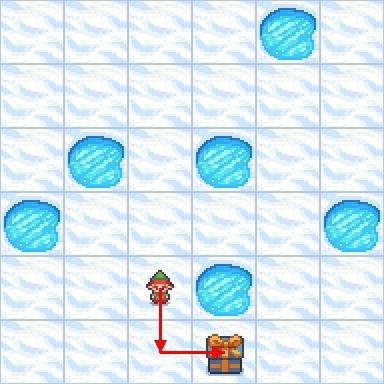}}{Tool result}}
\csrow{I check the new drawing the same way, one move at a time.\newline - D to (6,3): ice\newline - R to (6,4): gift\newline Following the new arrows, I move to (6,3) on ice and then to the gift at (6,4). The route takes 2 moves and never steps onto a hole.\newline So the moves are D,R. \csans{D,R}}{}
\end{cscard}

\begin{cscard}{Frozen Lake, \texttt{switch} trajectory on the same question}
\csnote{After the drawn path enters the same hole, the trajectory switches to \texttt{image\_editing} and generates the corrected path itself.}
\csrow{\textbf{Question.} You are a maze solver. Your goal is to guide a player from the start to the goal on a grid map while avoiding holes, using the fewest moves. The player can move one square at a time in the directions left (L), right (R), up (U), or down (D). Moving off the edge has no effect, and falling into a hole results in failure. Reaching the goal means success. Answer with the move sequence, for example L,R,U,D.\newline \newline Please generate action plan for the input maze image.}{\csimgs{inpc}{\includegraphics[width=0.95\linewidth,height=3.0cm,keepaspectratio]{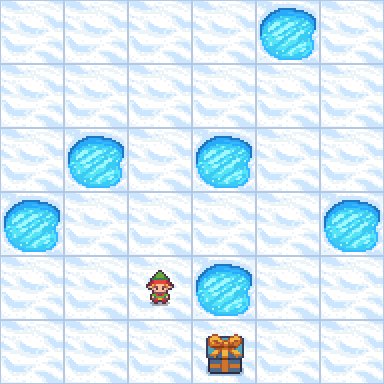}}{Input}}
\csrow{I will locate the elf so I can start the path at the player's actual square. \cscall{Point}{description=Elf}}{\csimgs{handc}{\includegraphics[width=0.95\linewidth,height=3.0cm,keepaspectratio]{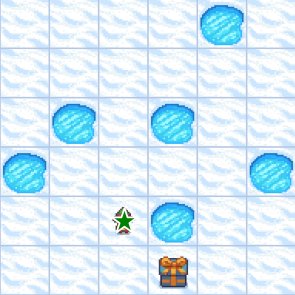}}{Tool result}}
\csrow{The elf is at row 5, column 3, pixel (160, 288). I will locate the gift next. \cscall{Point}{description=Gift}}{\csimgs{handc}{\includegraphics[width=0.95\linewidth,height=3.0cm,keepaspectratio]{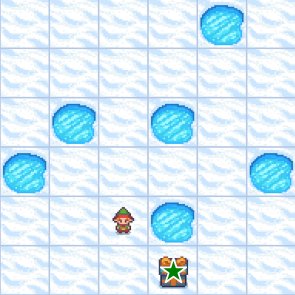}}{Tool result}}
\csrow{The gift is at row 6, column 4, pixel (224, 352). I will locate the ice holes to check which squares the path must avoid. \cscall{Point}{description=Ice Holes}}{\csimgs{handc}{\includegraphics[width=0.95\linewidth,height=3.0cm,keepaspectratio]{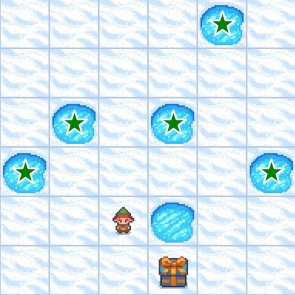}}{Tool result}}
\csrow{I used Point to locate the elf at (5,3), the gift at (6,4), and the holes at (1,5), (3,2), (3,4), (4,1), and (4,6), then I marked them onto the grid map. Squares are labeled (row, column) with the top-left as (1,1).\newline \textasciigrave\textasciigrave\textasciigrave{}\newline FFFFHF\newline FFFFFF\newline FHFHFF\newline HFFFFH\newline FFSFFF\newline FFFGFF\newline \textasciigrave\textasciigrave\textasciigrave{}\newline The gift at (6,4) is very close to the elf at (5,3), so I will take a direct path by stepping to the right and then down to reach it while avoiding the known holes.\newline - Right: (5,3) -\textgreater{} (5,4)\newline - Down: (5,4) -\textgreater{} (6,4)\newline This route should stay on safe ice and reach the gift at (6,4) quickly from the elf at (5,3). I will draw these moves to confirm the path visually. \cscall{Draw2DPath}{start\_point=[160.0, 288.0], directions=R,D, pixel\_coordinate=True}}{\csimgs{handc}{\includegraphics[width=0.95\linewidth,height=3.0cm,keepaspectratio]{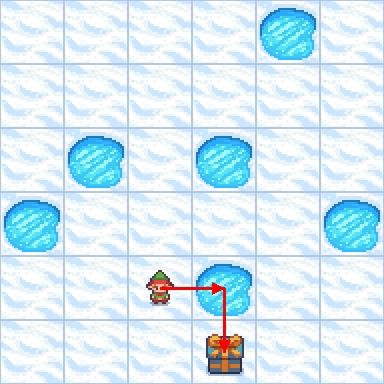}}{Tool result}}
\csrow{I follow the red arrows from the elf one move at a time and look at what each square is in the image.\newline - R to (5,4): hole\newline The move to (5,4) lands on a hole, so this path fails immediately. My coordinate-based route choice was incorrect, and Draw2DPath will only render the exact moves I supply even if they step into a hole. Since the move list is wrong, I need to stop relying on the Point coordinates alone and use the maze image itself to trace a safe route. I will switch from Tool-assisted reasoning to Image-generation-assisted reasoning. I will draw a route directly on the maze image from the elf at (5,3) to the gift at (6,4) that stays off the holes, then I will read the move sequence from that drawn path. \csgen}{\csimgs{mindc}{\includegraphics[width=0.95\linewidth,height=3.0cm,keepaspectratio]{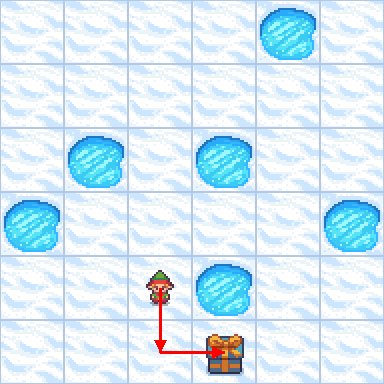}}{Generated}}
\csrow{In my drawing, I start at the elf at row 5, column 3. The first red move goes down to row 6, column 3, and that square is a frozen safe square (not a hole). The second red move goes right to row 6, column 4, which is the gift, and it is reached without stepping on any hole. The move sequence is D,R. \csans{D,R}}{}
\end{cscard}

\begin{cscard}{Visual Search, \texttt{tool} route}
\csrow{\textbf{Question.} Is the pillow located on the right side of a chair?}{\csimgs{inpc}{\includegraphics[width=0.95\linewidth,height=3.0cm,keepaspectratio]{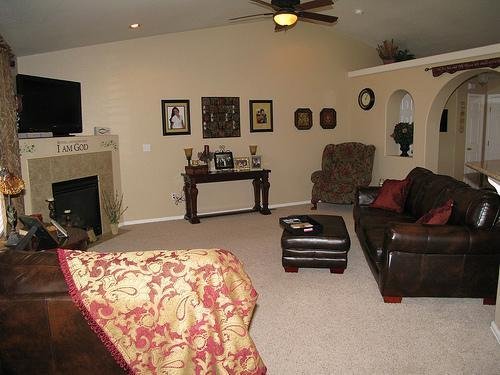}}{Input}}
\csrow{The user is asking a yes/no question: ``Is the pillow located on the right side of a chair?''. First, I need to identify all pillows and chairs in the image. I can see a large brown leather sofa on the right, which can be considered a type of chair. There is also a patterned armchair further back, between the sofa and a small table. On the brown leather sofa, there are two red pillows. One is on the left end of the sofa, and the other is on the right end of the sofa. Therefore, there is indeed a pillow located on the right side of a chair (the sofa). So the answer should be ``yes''. To be absolutely sure, I will zoom in on the sofa area to confirm the placement of the pillows. I will select the region containing the sofa. A suitable bounding box would be [0.6, 0.6, 0.95, 0.9] to focus on the right side of the sofa where one of the red pillows is. \cscall{Crop}{coordinates=[0.6,0.6,0.95,0.9]}}{\csimgs{handc}{\includegraphics[width=0.95\linewidth,height=3.0cm,keepaspectratio]{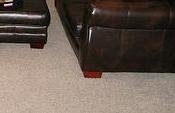}}{Tool result}}
\csrow{My previous action was incorrect as it focused on the bottom part of the sofa, completely missing the pillows. I need to re-examine the original image and select a new bounding box that captures the pillows on the sofa. The sofa is located on the right side of the image. I can see two red pillows on it. One is on the left side of the sofa, and the other is on the right side. Since a sofa is a type of chair, and there is a pillow on the right side of it, the answer to the question should be ``yes''. To confirm this, I will zoom in on the entire sofa. A bounding box covering the area from approximately x=0.6 to x=1.0 and y=0.45 to y=0.8 should capture the sofa and the pillows clearly. \cscall{Crop}{coordinates=[0.6,0.45,1.0,0.8]}}{\csimgs{handc}{\includegraphics[width=0.95\linewidth,height=3.0cm,keepaspectratio]{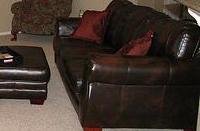}}{Tool result}}
\csrow{In observation 2, I can clearly see a brown leather sofa, which can be considered a type of chair. On this sofa, there are two red pillows. One pillow is on the left side of the sofa, and the other one is positioned towards the right side of the sofa. The question is a yes/no question asking if `a pillow' is on the right side of a chair. Since there is clearly a pillow on the right side of the sofa (chair), the answer is yes. The current view is sufficient to make this determination. \csans{yes}}{}
\end{cscard}

\begin{cscard}{Visual Search, \texttt{image\_editing} route on the same question}
\csrow{\textbf{Question.} Is the pillow located on the right side of a chair?}{\csimgs{inpc}{\includegraphics[width=0.95\linewidth,height=3.0cm,keepaspectratio]{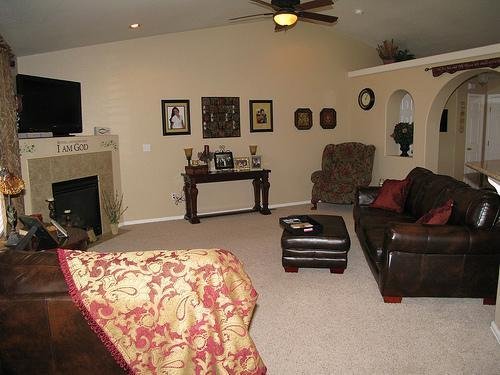}}{Input}}
\csrow{Start by scanning the living room for a single-seat chair: on the back wall, slightly right of the center of the image and just left of the arched doorway, there is an upholstered armchair with a busy, patterned fabric. Next, look for a pillow in the scene; the most noticeable one is a reddish cushion resting on the dark leather seating along the far right side of the room. To highlight the key item needed for the question, place the red bounding box tightly around that reddish pillow on the right-hand leather couch, including the full cushion but not much of the surrounding couch. \csgen}{\csimgs{mindc}{\includegraphics[width=0.95\linewidth,height=3.0cm,keepaspectratio]{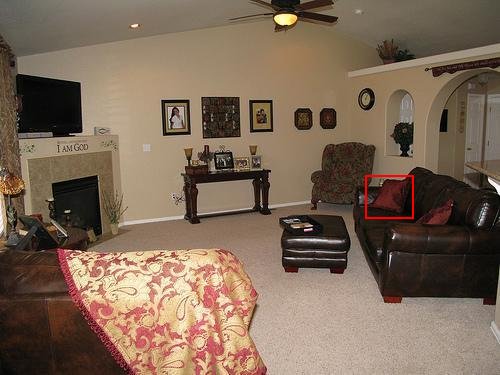}}{Generated}}
\csrow{With the highlighted region, you can clearly see the reddish pillow sitting on the dark leather couch at the far right of the image. The upholstered patterned chair is positioned nearer the middle-right area of the room, closer to the back wall and left of the couch. Comparing their horizontal positions, the pillow (on the right couch) is located further to the right than the chair, so the pillow is on the right side of the chair. Yes. \csans{Yes}}{}
\end{cscard}

\begin{cscard}{Depth, \texttt{tool} route}
\csrow{\textbf{Question.} Multiple points are circled on the image, labeled by letters beside each circle. Which point is the closest to the camera?\newline Answer with the letter of your choice, for example A.}{\csimgs{inpc}{\includegraphics[width=0.95\linewidth,height=3.0cm,keepaspectratio]{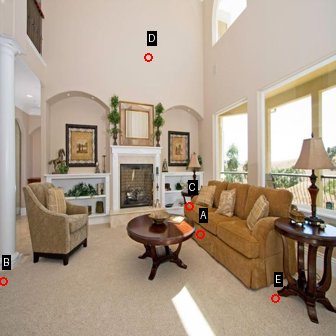}}{Input}}
\csrow{I'm looking at a bright living room with a sofa on the right, chairs on the left, a coffee table in the middle, and a fireplace and tall wall in back. Point A is on the front face/edge of the right-hand sofa. Point C is also on the right-hand sofa, higher up near the arm/back area. Point B sits on the carpeted floor at the far left edge of the image. Point E is on the carpeted floor near the right-side furniture. Point D is on the upper wall area above the fireplace. From the photo alone it's hard to be confident about which circled spot is closest, so I will use the EstimateDepth tool. \cscall{EstimateDepth}{}}{\csimgs{handc}{\includegraphics[width=0.95\linewidth,height=3.0cm,keepaspectratio]{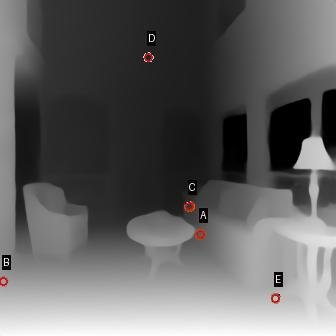}}{Tool result}}
\csrow{On the depth map returned by EstimateDepth the lettered circles mark the points, so I read the brightness inside each circle on a 0-100 scale: A $\sim$ 36, B $\sim$ 63, C $\sim$ 20, D $\sim$ 13, E $\sim$ 73. From brightest to darkest: E \textgreater{} B \textgreater{} A \textgreater{} C \textgreater{} D. Brighter means closer, so point E is the closest to the camera. \csans{E}}{}
\end{cscard}

\begin{cscard}{Depth, \texttt{image\_editing} route on the same question}
\csrow{\textbf{Question.} Multiple points are circled on the image, labeled by letters beside each circle. Which point is the closest to the camera?\newline Answer with the letter of your choice, for example A.}{\csimgs{inpc}{\includegraphics[width=0.95\linewidth,height=3.0cm,keepaspectratio]{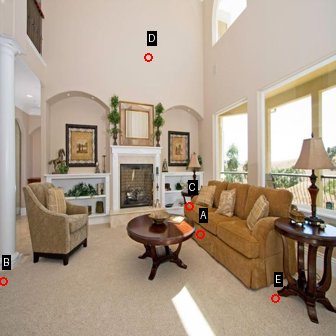}}{Input}}
\csrow{I'm looking at a bright living room with tall walls and large windows. Point A sits on the front face of the tan sofa near the seating area. Point C is also on the sofa, closer to the arm/back area. Point B is down on the carpeted floor at the far left edge of the scene. Point E is on the carpeted floor near the right side, close to the sofa and side table. Point D is on the upper wall area above the fireplace region. To decide which is closest, I'll generate a full-image depth map and then compare the depth values at A, B, C, D, and E. \csgen}{\csimgs{mindc}{\includegraphics[width=0.95\linewidth,height=3.0cm,keepaspectratio]{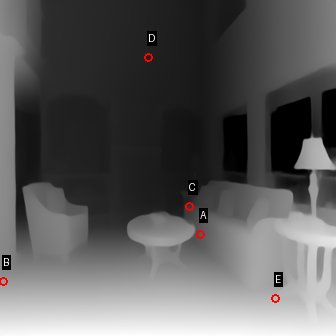}}{Generated}}
\csrow{On the generated depth map the lettered circles mark the points, so I read the brightness inside each circle on a 0-100 scale: A $\sim$ 34, B $\sim$ 60, C $\sim$ 22, D $\sim$ 13, E $\sim$ 71. From brightest to darkest: E \textgreater{} B \textgreater{} A \textgreater{} C \textgreater{} D. Brighter means closer, so point E is the closest to the camera. \csans{E}}{}
\end{cscard}

\begin{cscard}{Jigsaw, \texttt{tool} route}
\csnote{The trajectory assembles every candidate arrangement with RearrangeTiles before it compares the seams.}
\csrow{\textbf{Question.} The image below is divided into four parts by white strips, forming a 2x2 jigsaw puzzle. The parts are labeled ``1'' (top-left), ``2'' (top-right), ``3'' (bottom-left), and ``4'' (bottom-right). These parts are from a single original image but have been shuffled. Your task is to determine the correct arrangement of the physically labeled parts to reconstruct the natural image.\newline \newline Select the correct statement from the following choices:\newline \newline (A) The top-left part should be Part 4; the top-right part should be Part 1; the bottom-left part should be Part 3; and the bottom-right part should be Part 2.\newline (B) The top-left part should be Part 1; the top-right part should be Part 2; the bottom-left part should be Part 3; and the bottom-right part should be Part 4.\newline (C) The top-left part should be Part 3; the top-right part should be Part 2; the bottom-left part should be Part 1; and the bottom-right part should be Part 4.\newline (D) The top-left part should be Part 2; the top-right part should be Part 1; the bottom-left part should be Part 4; and the bottom-right part should be Part 3.}{\csimgs{inpc}{\includegraphics[width=0.95\linewidth,height=3.0cm,keepaspectratio]{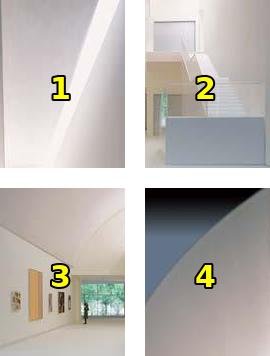}}{Input}}
\csrow{To decide which arrangement restores the picture, I will assemble all 4 options of this 2x2 puzzle with RearrangeTiles before judging any of them, beginning with option A (Parts 4 and 1 on top, Parts 3 and 2 at the bottom). \cscall{RearrangeTiles}{layout=2x2, order=[4, 1, 3, 2], strip\_width=20}}{\csimgs{handc}{\includegraphics[width=0.95\linewidth,height=3.0cm,keepaspectratio]{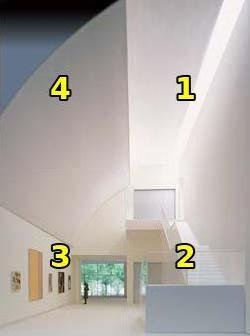}}{Tool result}}
\csrow{img\_2 shows option A assembled. I will not judge it yet; I will also assemble option C (Parts 3 and 2 on top, Parts 1 and 4 at the bottom) so the versions can be compared side by side. \cscall{RearrangeTiles}{layout=2x2, order=[3, 2, 1, 4], strip\_width=20}}{\csimgs{handc}{\includegraphics[width=0.95\linewidth,height=3.0cm,keepaspectratio]{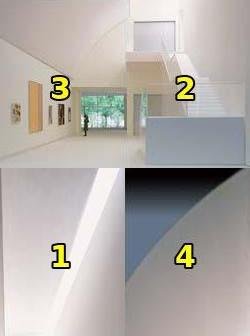}}{Tool result}}
\csrow{img\_3 shows option C assembled. Before deciding, I also build option B (Parts 1 and 2 on top, Parts 3 and 4 at the bottom). \cscall{RearrangeTiles}{layout=2x2, order=[1, 2, 3, 4], strip\_width=20}}{\csimgs{handc}{\includegraphics[width=0.95\linewidth,height=3.0cm,keepaspectratio]{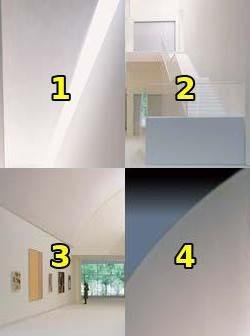}}{Tool result}}
\csrow{img\_4 shows option B assembled. Finally, I assemble the last one, option D (Parts 2 and 1 on top, Parts 4 and 3 at the bottom). \cscall{RearrangeTiles}{layout=2x2, order=[2, 1, 4, 3], strip\_width=20}}{\csimgs{handc}{\includegraphics[width=0.95\linewidth,height=3.0cm,keepaspectratio]{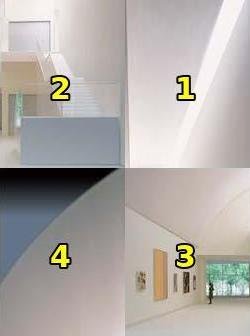}}{Tool result}}
\csrow{Now every option is assembled, so I can compare the versions where the parts meet: the upper half of the vertical seam, the lower half of the vertical seam, the left half of the horizontal seam and the right half of the horizontal seam. In img\_2 (option A), all seams line up without a visible break. In img\_3 (option C), the upper half of the vertical seam joins naturally; the lower half of the vertical seam shows an obvious break, the content on the two sides does not continue; the left half of the horizontal seam breaks clearly: colors and shapes jump across it; the right half of the horizontal seam breaks clearly: colors and shapes jump across it. In img\_4 (option B), the upper half of the vertical seam shows an obvious break, the content on the two sides does not continue; the lower half of the vertical seam breaks clearly: colors and shapes jump across it; the left half of the horizontal seam breaks clearly: colors and shapes jump across it; the right half of the horizontal seam does not line up: there is a sharp change right at it. In img\_5 (option D), the upper half of the vertical seam breaks clearly: colors and shapes jump across it; the lower half of the vertical seam shows an obvious break, the content on the two sides does not continue; the left half of the horizontal seam shows an obvious break, the content on the two sides does not continue; the right half of the horizontal seam shows an obvious break, the content on the two sides does not continue. Only img\_2 joins all parts without a break, so option A is the correct arrangement. \csans{A}}{}
\end{cscard}

\begin{cscard}{Jigsaw, \texttt{image\_editing} route on the same question}
\csrow{\textbf{Question.} The image below is divided into four parts by white strips, forming a 2x2 jigsaw puzzle. The parts are labeled ``1'' (top-left), ``2'' (top-right), ``3'' (bottom-left), and ``4'' (bottom-right). These parts are from a single original image but have been shuffled. Your task is to determine the correct arrangement of the physically labeled parts to reconstruct the natural image.\newline \newline Select the correct statement from the following choices:\newline \newline (A) The top-left part should be Part 4; the top-right part should be Part 1; the bottom-left part should be Part 3; and the bottom-right part should be Part 2.\newline (B) The top-left part should be Part 1; the top-right part should be Part 2; the bottom-left part should be Part 3; and the bottom-right part should be Part 4.\newline (C) The top-left part should be Part 3; the top-right part should be Part 2; the bottom-left part should be Part 1; and the bottom-right part should be Part 4.\newline (D) The top-left part should be Part 2; the top-right part should be Part 1; the bottom-left part should be Part 4; and the bottom-right part should be Part 3.}{\csimgs{inpc}{\includegraphics[width=0.95\linewidth,height=3.0cm,keepaspectratio]{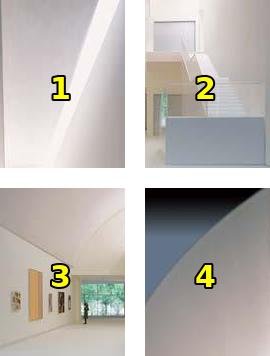}}{Input}}
\csrow{To solve this 2x2 jigsaw puzzle, I will start by analyzing the visual content of each piece and looking for clues that indicate their proper placement.\par Piece 1 (labeled `1') shows a sharply defined diagonal white beam of light or shadow cutting across a plain, tall, white wall. The lighting suggests this is an upper part of the space, likely near a ceiling or a light source.\par Piece 2 (labeled `2') contains a staircase, a handrail, and a landing, with minimalist architecture and a muted color palette. The spatial arrangement indicates this part should be on the upper right, where a staircase would logically ascend.\par Piece 3 (labeled `3') features a lower wall with artwork and a large window opening to greenery, as well as some visible floor. The presence of the window, the artwork, and the floor all suggest this is a lower section, likely the bottom left of the composition.\par Piece 4 (labeled `4') displays a curved, shadowed ceiling with a dark upper edge. This is clearly the uppermost part of the room and should be placed at the top of the reconstructed image, likely on the left or right depending on the curvature.\par Next, I will reason about the natural transitions and boundaries:\newline - The curved ceiling in Piece 4 would naturally continue into the wall and light in Piece 1, suggesting that 4 is above 1.\newline - The staircase in Piece 2 must be above the floor and wall space of Piece 3, so 2 is above 3.\newline - The left side of Piece 3 has a curve that matches the curve in Piece 4, indicating that 4 is top left and 3 is bottom left.\newline - Piece 1's sharp diagonal matches the angle of light that appears above the staircase in Piece 2, suggesting they are vertically aligned, with 1 above 2.\par Given all these visual cues, the correct arrangement is:\newline Top-left: Piece 4\newline Top-right: Piece 1\newline Bottom-left: Piece 3\newline Bottom-right: Piece 2\par This matches statement (A): The top-left part should be Part 4; the top-right part should be Part 1; the bottom-left part should be Part 3; and the bottom-right part should be Part 2. \csgen}{\csimgs{mindc}{\includegraphics[width=0.95\linewidth,height=3.0cm,keepaspectratio]{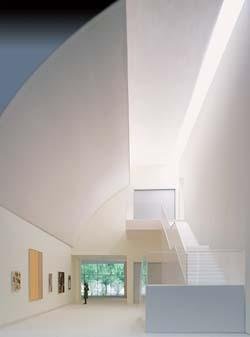}}{Generated}}
\csrow{Now that I have assembled the puzzle using my proposed arrangement-{}-top-left: Part 4, top-right: Part 1, bottom-left: Part 3, bottom-right: Part 2-{}-I will carefully examine the resulting image for visual coherence and natural flow.\par First, I observe the upper left corner, where the curved, shadowed ceiling from Part 4 transitions seamlessly into the adjacent wall in Part 1. The gradient and curve in the ceiling are smooth, with no jarring color or form discontinuities. The diagonal beam of light in Part 1 aligns perfectly with the ceiling's curvature, reinforcing a natural architectural lighting effect.\par Looking to the lower left, the wall with art and window from Part 3 is well integrated beneath the curved ceiling. The boundary between ceiling and wall is continuous, and the perspective of the room, including the artwork and window, matches the expected vanishing points and scale. The floor and window area sit comfortably below the upper architectural elements, providing spatial depth.\par On the right, the staircase in Part 2 sits logically above the lower wall space and extends upward to join the space illuminated by the light beam in Part 1. The handrail, stairs, and landing are all spatially coherent, and the lighting from above matches the natural expectation for such an interior.\par Overall, each boundary-{}-whether architectural or tonal-{}-flows smoothly across piece divisions, with no mismatched edges or abrupt changes. The composition reads as a single, coherent interior scene, with the ceiling, walls, staircase, and window logically placed and visually unified.\par Based on this detailed verification, the answer is (A): The top-left part should be Part 4; the top-right part should be Part 1; the bottom-left part should be Part 3; and the bottom-right part should be Part 2. \csans{A}}{}
\end{cscard}

\subsection{Trajectories on the Test Benchmarks}
\label{sec:supp_cs_test}
\Cref{fig:cs_test} shows first samples of \miha-SFT on five test benchmarks, each condensed into one row with excerpts of its reasoning. All of them end in a correct answer.
\Cref{fig:switch_when} contrasts samples of the multi-route models on one VStar and one VisPuzzle question after a right and after a wrong first visual step.

\begin{figure}[!htbp]
\centering
\includegraphics[width=\linewidth]{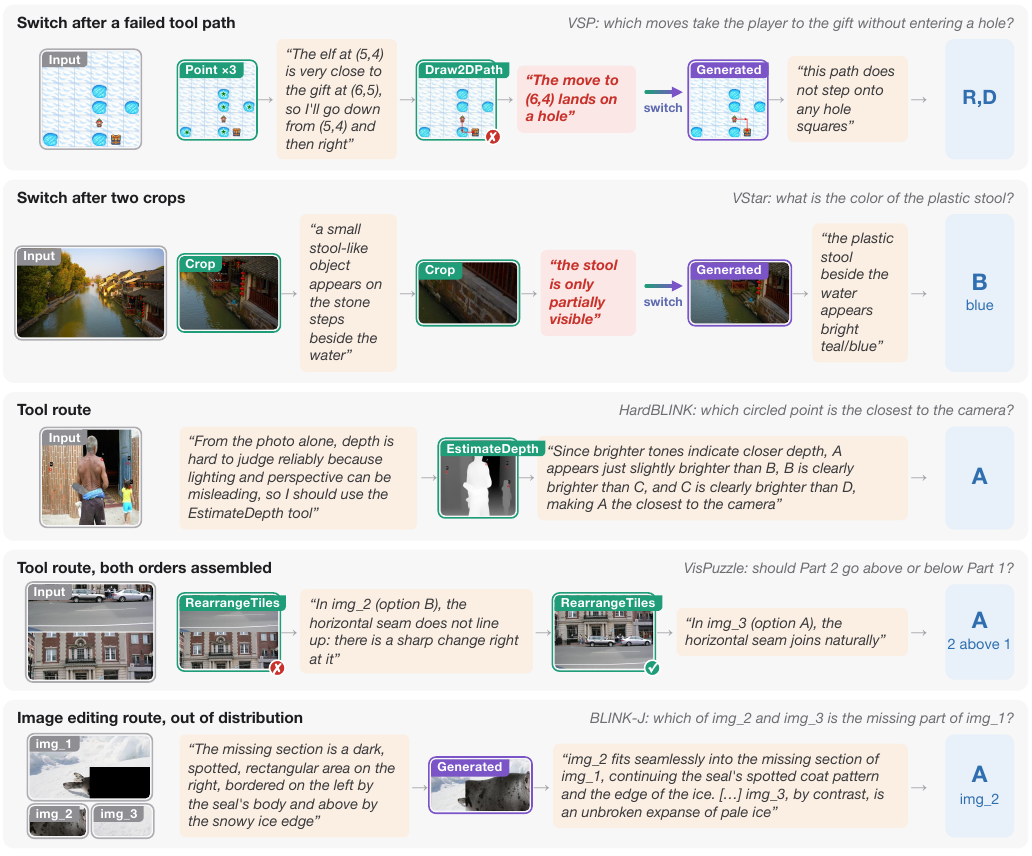}
\caption{Trajectories of \miha-SFT on the test benchmarks, one per row. Each row shows the input, the tool results (green) and generated images (purple) in order, excerpts of the model's reasoning between them, and the final answer. A cross or a check on a tool result marks a wrong or a right step. All five are first samples and answer correctly.}
\label{fig:cs_test}
\end{figure}

\begin{figure}[!htbp]
\centering
\includegraphics[width=\linewidth]{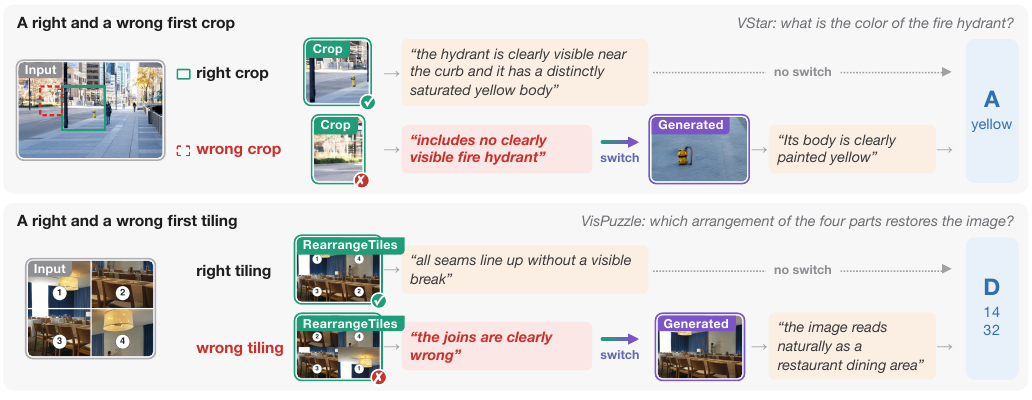}
\caption{Switching after a failed first visual step. Top: two samples of the multi-route model on one VStar question, with their first crops drawn on the input. After the right crop, the model answers from the crop; after the crop that misses the target, it switches to \texttt{image\_editing} and answers from the image it generates. Bottom: the same contrast on VisPuzzle, where the tool returns the parts in the arrangement of one option. The model accepts the right arrangement; after an arrangement that breaks at the seams, it switches to \texttt{image\_editing} and answers from the assembled image it generates. Quotes are excerpts of its reasoning. Part numbers are enlarged; the top input and generated image are shown zoomed in.}
\label{fig:switch_when}
\end{figure}

\subsubsection{Paths That Leave the Map}
\label{sec:supp_cs_offmap}
The two samples below come from the multi-route model on VSP (\cref{sec:exp_switch}). In each, the first drawn path passes the goal and then leaves the map, a failure that no training path shows.

\begin{cscard}{VSP, multi-route model: a path that leaves the map}
\csnote{The drawn path passes the gift and its last move leaves the map. The model reads that move as off the grid, switches to \texttt{image\_editing} and answers correctly.}
\csrow{\textbf{Question.} You are a maze solver. Your goal is to guide a player from the start to the goal on a grid map while avoiding holes, using the fewest moves. The player can move one square at a time in the directions left (L), right (R), up (U), or down (D). Moving off the edge has no effect, and falling into a hole results in failure. Reaching the goal means success. Answer with the move sequence, for example L,R,U,D.\newline \newline Please generate action plan for the input maze image.}{\csimgs{inpc}{\includegraphics[width=0.95\linewidth,height=3.0cm,keepaspectratio]{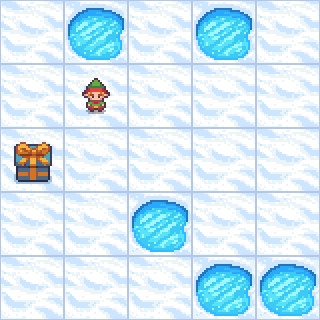}}{Input}}
\csrow{I will locate the elf so I can start the path at the player's actual square. \cscall{Point}{description=Elf}}{\csimgs{handc}{\includegraphics[width=0.95\linewidth,height=3.0cm,keepaspectratio]{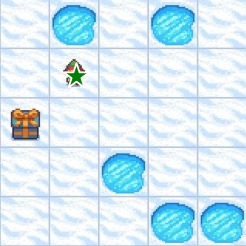}}{Tool result}}
\csrow{The elf is at row 2, column 2, pixel (97.6, 99.2). I will locate the gift next. \cscall{Point}{description=Gift}}{\csimgs{handc}{\includegraphics[width=0.95\linewidth,height=3.0cm,keepaspectratio]{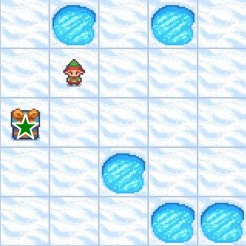}}{Tool result}}
\csrow{The gift is at row 3, column 1, pixel (32.32, 164.8). I will locate the ice holes to check which squares the path must avoid. \cscall{Point}{description=Ice Holes}}{\csimgs{handc}{\includegraphics[width=0.95\linewidth,height=3.0cm,keepaspectratio]{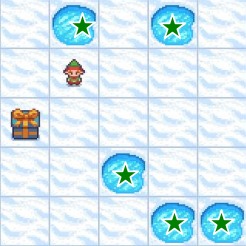}}{Tool result}}
\csrow{I locate the elf at (2,2), the gift at (3,1), and the holes at (1,2), (4,3), (5,4), and (5,5), and I lay these onto the grid as S, G, H, and F. I use (row, column) coordinates with the top-left square as (1,1).\newline \textasciigrave\textasciigrave\textasciigrave{}\newline FHFHF\newline FSFFF\newline GFFFF\newline FFHFF\newline FFFHH\newline \textasciigrave\textasciigrave\textasciigrave{}\newline From the elf at (2,2), I will step down to (3,2) and then go left onto the gift at (3,1), continuing left once more to stay on safe ice. This should avoid all the holes while reaching the goal area quickly.\newline - Down: (2,2) $\rightarrow$ (3,2)\newline - Left: (3,2) $\rightarrow$ (3,1) $\rightarrow$ (3,0)\newline This path looks clear of holes and should take me from (2,2) through (3,2) and onto the gift at (3,1) in a short sequence. I will have Draw2DPath render these moves so I can follow the arrows exactly as drawn. \cscall{Draw2DPath}{start\_point=[97.6, 99.2], directions=D,L,L, pixel\_coordinate=True}}{\csimgs{handc}{\includegraphics[width=0.95\linewidth,height=3.0cm,keepaspectratio]{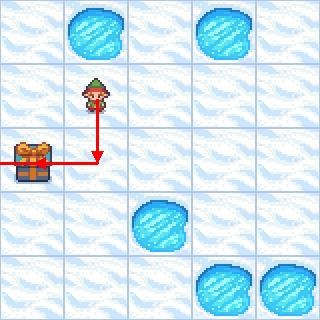}}{Tool result}}
\csrow{Reading the red arrows one move at a time from (2,2), I note what each landing square shows in the image.\newline - D to (3,2): ice\newline - L to (3,1): gift\newline - L to (3,0): off grid (no effect)\newline The drawn move line reaches the gift at (3,1) but then continues with an off-grid step, so it does not stop on the gift as required. Because the route ends off the map, it is not a valid solution. My coordinate-based move list clearly overshot the goal, and Draw2DPath will faithfully draw whatever moves I specify even if they continue past the gift. To avoid another mismatch between intent and the actual arrow sequence, I will stop relying on the coordinate moves alone and instead trace the intended route directly on the maze image first. I will switch from Tool-assisted reasoning to Image-generation-assisted reasoning. I will draw a route from the elf at (2,2) to the gift at (3,1) that stays on ice and avoids the holes at (1,2), (4,3), (5,4), and (5,5). After drawing it, I will read the move directions from the traced path. \csgen}{\csimgs{mindc}{\includegraphics[width=0.95\linewidth,height=3.0cm,keepaspectratio]{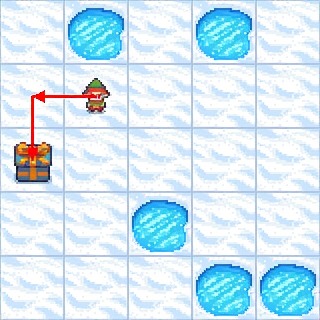}}{Generated}}
\csrow{In my drawing, I start at the elf at row 2, column 2. The first red arrow goes left to row 2, column 1, which is a frozen surface and not a hole, so it is safe. The second red arrow goes down to row 3, column 1, which is the gift square, so the route ends exactly on the goal. L,D \csans{L,D}}{}
\end{cscard}

\begin{cscard}{VSP, multi-route model: a second path that leaves the map}
\csnote{The drawn path passes the gift and its last move leaves the map. The model reads the square beyond the edge as ice, rejects the path because it does not stop on the gift, switches and answers correctly.}
\csrow{\textbf{Question.} You are a maze solver. Your goal is to guide a player from the start to the goal on a grid map while avoiding holes, using the fewest moves. The player can move one square at a time in the directions left (L), right (R), up (U), or down (D). Moving off the edge has no effect, and falling into a hole results in failure. Reaching the goal means success. Answer with the move sequence, for example L,R,U,D.\newline \newline Please generate action plan for the input maze image.}{\csimgs{inpc}{\includegraphics[width=0.95\linewidth,height=3.0cm,keepaspectratio]{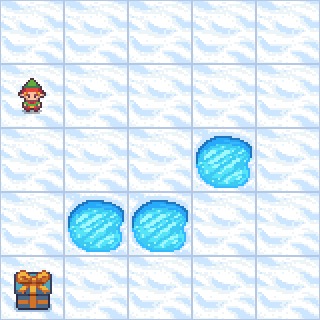}}{Input}}
\csrow{I will locate the elf so I can start the path at the player's actual square. \cscall{Point}{description=Elf}}{\csimgs{handc}{\includegraphics[width=0.95\linewidth,height=3.0cm,keepaspectratio]{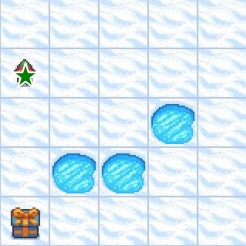}}{Tool result}}
\csrow{The elf is at row 2, column 1, pixel (32, 99). I will locate the gift next. \cscall{Point}{description=Gift}}{\csimgs{handc}{\includegraphics[width=0.95\linewidth,height=3.0cm,keepaspectratio]{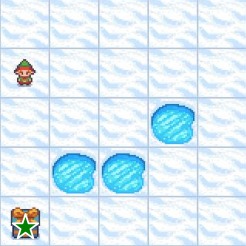}}{Tool result}}
\csrow{The gift is at row 5, column 1, pixel (32, 295). I will locate the ice holes to check which squares the path must avoid. \cscall{Point}{description=Ice Holes}}{\csimgs{handc}{\includegraphics[width=0.95\linewidth,height=3.0cm,keepaspectratio]{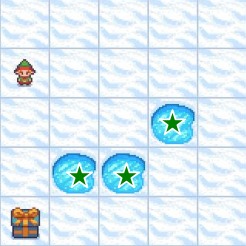}}{Tool result}}
\csrow{I locate the elf at (2,1), the gift at (5,1), and the holes at (4,2), (4,3), and (3,4), and I lay these onto the grid as S, G, and H with F for safe ice. Squares are addressed as (row, column) with the top-left corner as (1,1).\newline \textasciigrave\textasciigrave\textasciigrave{}\newline FFFFF\newline SFFFF\newline FFFHF\newline FHHFF\newline GFFFF\newline \textasciigrave\textasciigrave\textasciigrave{}\newline I will go straight down from (2,1) through (3,1) and (4,1) to reach (5,1), then take one step left to finish. This keeps clear of the hole squares marked in column 2 and at (3,4).\newline - Down: (2,1) $\rightarrow$ (3,1) $\rightarrow$ (4,1) $\rightarrow$ (5,1)\newline - Left: (5,1) $\rightarrow$ (5,0)\newline This path should stay on ice the whole way and land exactly on the gift at (5,1). It also matches the Manhattan distance of 4, so it should be the shortest route. \cscall{Draw2DPath}{start\_point=[32.0, 99.0], directions=D,D,D,L, pixel\_coordinate=True}}{\csimgs{handc}{\includegraphics[width=0.95\linewidth,height=3.0cm,keepaspectratio]{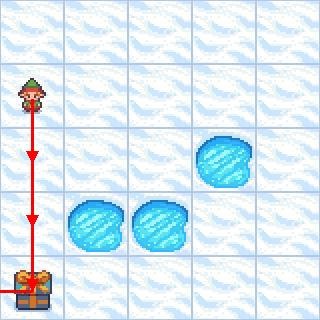}}{Tool result}}
\csrow{Reading the red arrows one move at a time from (2,1), I note what each landing square shows in the image.\newline - D to (3,1): ice\newline - D to (4,1): ice\newline - D to (5,1): gift\newline - L to (5,0): ice\newline The drawn line reaches the gift at (5,1) and then continues with a move to (5,0), so the route does not stop on the gift. Because the run must end exactly on (5,1), this move sequence fails the final condition. My coordinate-based move list was mistaken about where to stop, and Draw2DPath will only render whatever moves I specify even if they overshoot the goal. To avoid repeating this kind of mismatch, I will rely on a directly drawn route on the maze image rather than constructing another risky move list from the Point coordinates. I will switch from Tool-assisted reasoning to Image-generation-assisted reasoning. I will draw a clean route on the maze image from the elf at (2,1) to the gift at (5,1) while keeping off the holes at (4,2), (4,3), and (3,4). After that, I will read the move directions from the drawn path. \csgen}{\csimgs{mindc}{\includegraphics[width=0.95\linewidth,height=3.0cm,keepaspectratio]{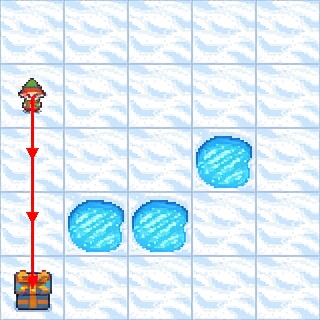}}{Generated}}
\csrow{Tracing my drawing from the elf at row 2, column 1: the first red arrow goes down to row 3, column 1 (a frozen square, safe). The second arrow goes down to row 4, column 1 (also frozen and safe). The third arrow goes down to row 5, column 1, which is the gift, and that square is safe as well. The path never steps onto the nearby holes and ends on the goal. D,D,D \csans{D,D,D}}{}
\end{cscard}
\clearpage

\subsection{Before and After Reinforcement Learning}
\label{sec:supp_cs_rl}
On each question below, \miha-SFT answers wrongly on its first sample, and \miha-RL answers correctly through another route.

\begin{cscard}{HardBLINK, \miha-SFT (\texttt{image\_editing})}
\csnote{The generated image is not a depth map.}
\csrow{\textbf{Question.} Multiple points are circled on the image, labeled by letters beside each circle. Which point is the closest to the camera?\newline Answer with the letter of your choice, for example A.}{\csimgs{inpc}{\includegraphics[width=0.95\linewidth,height=3.0cm,keepaspectratio]{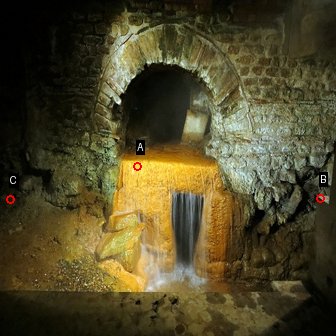}}{Input}}
\csrow{The photo shows a stone cave passage with a bright yellow-orange panel or wall at the opening, and a dark, misty passage behind it. Point A is marked on the flat, illuminated surface near the top of that feature at the passage's entrance. Points B and C hang off portions of the rough rock wall to the right and at the far edge of the scene, respectively. The masonry lines and occlusion in the tunnel suggest A lies in front of the darker recesses, while B and C sit farther down the continuous rocky surface. These closings support A at A, but for more confidence I will generate a full-image depth map and then compare the marked point intensities on it. \csgen}{\csimgs{mindc}{\includegraphics[width=0.95\linewidth,height=3.0cm,keepaspectratio]{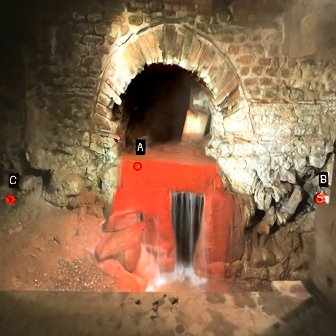}}{Generated}}
\csrow{On the depth map, the lettered circles indicate the points to compare. Point A's circle is filled with a medium shade of light red on the yellow-orange surface, point C's circle is also medium red but on the stone ground at the left, and point B's circle is light red to medium red on the rock wall at the right. Since brighter areas indicate closer depth and A is just slightly brighter than C while C and B are more similar, A is closest to the camera at A. \csans{A}}{}
\csgt{B}{wrong}
\end{cscard}

\begin{cscard}{HardBLINK, \miha-RL on the same question (\texttt{tool})}
\csrow{\textbf{Question.} Multiple points are circled on the image, labeled by letters beside each circle. Which point is the closest to the camera?\newline Answer with the letter of your choice, for example A.}{\csimgs{inpc}{\includegraphics[width=0.95\linewidth,height=3.0cm,keepaspectratio]{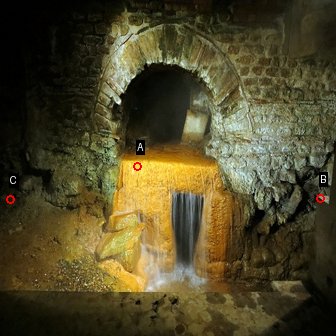}}{Input}}
\csrow{The photo shows a stone cave or ruin interior with an arched opening in the back and a wall with rough, uneven stone in the foreground. A is on the rough stone wall surface below the arch opening, near the illuminated edge where a small waterfall pours down. B is on the rock face on the right side of the scene. C is also on the rock face on the left side. From appearance alone, it's hard to be sure which point is closest, so I should use the EstimateDepth tool on the image. \cscall{EstimateDepth}{}}{\csimgs{handc}{\includegraphics[width=0.95\linewidth,height=3.0cm,keepaspectratio]{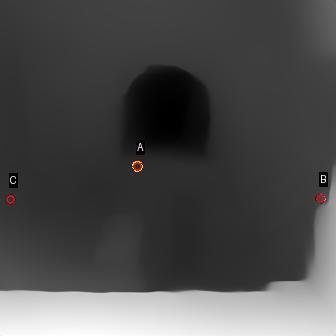}}{Tool result}}
\csrow{On the depth map, the lettered circles mark the points directly. A is a medium gray inside its circle, B is also medium gray inside its circle, and C is dark gray inside its circle. Since brighter areas indicate closer depth, C is slightly darker than A or B, meaning B is the closest point to the camera. \csans{B}}{}
\csgt{B}{correct}
\end{cscard}

\begin{cscard}{VStar, \miha-SFT (\texttt{text\_reasoning})}
\csrow{\textbf{Question.} What is the color of the Apple logo?\newline (A) polychromatic\newline (B) red\newline (C) white\newline (D) silver\newline Answer with the option's letter from the given choices.}{\csimgs{inpc}{\includegraphics[width=0.95\linewidth,height=3.0cm,keepaspectratio]{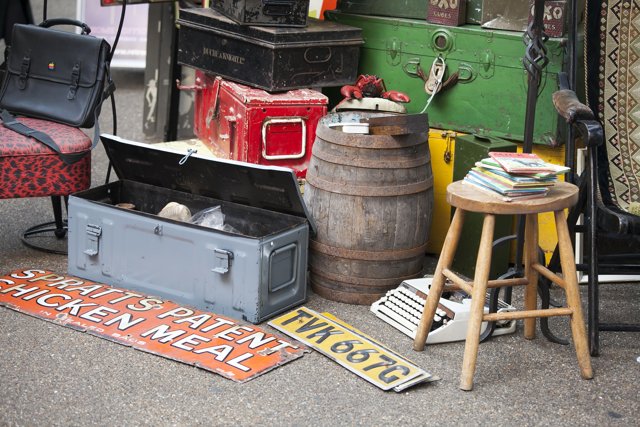}}{Input}}
\csrow{In the scene, a black leather briefcase sits on a chair to the left of the image. On the front of the briefcase, there is a small round Apple emblem. The emblem appears bright and light compared with the dark leather surface around it, standing out clearly as a solid light-colored patch.\par Looking at the options, the logo is not multicolored (polychromatic), nor is it a bright warm color like red, nor a metallic shade like silver. It is a plain, pale color consistent with a high-contrast logo.\par Therefore, the color of the Apple logo is white. \csans{C}}{}
\csgt{A}{wrong}
\end{cscard}

\begin{cscard}{VStar, \miha-RL on the same question (\texttt{tool})}
\csrow{\textbf{Question.} What is the color of the Apple logo?\newline (A) polychromatic\newline (B) red\newline (C) white\newline (D) silver\newline Answer with the option's letter from the given choices.}{\csimgs{inpc}{\includegraphics[width=0.95\linewidth,height=3.0cm,keepaspectratio]{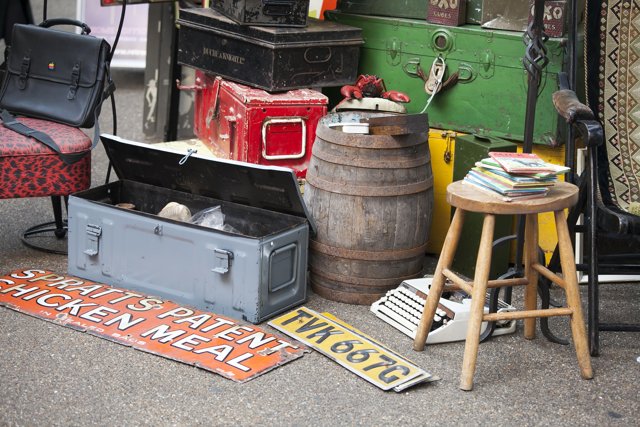}}{Input}}
\csrow{The user wants to know the color of the Apple logo. I need to find the Apple logo in the image first. I see a black bag on the left side of the image, and it has an Apple logo on it. To confirm the color of the logo, I need to zoom in on it. The logo is in the upper-left quadrant of the image. I will select a bounding box around the logo to get a closer look. A bounding box of [0.0, 0.1, 0.2, 0.4] should be sufficient to isolate the logo. \cscall{Crop}{coordinates=[0.0,0.1,0.2,0.4]}}{\csimgs{handc}{\includegraphics[width=0.95\linewidth,height=3.0cm,keepaspectratio]{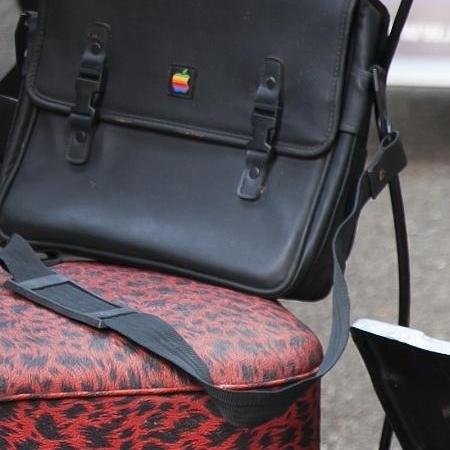}}{Tool result}}
\csrow{The crop shows the bag's upper front area with the Apple logo. Looking closely at the logo's surface, it has multiple bands of color: green, yellow, red, and blue, separated by black. This is a standard rainbow-colored Apple logo, which is a polychromatic (multiple colors) design.\par Therefore, the color of the Apple logo is (A) polychromatic. \csans{A}}{}
\csgt{A}{correct}
\end{cscard}

\endgroup

\end{document}